\documentclass[10pt,twocolumn,letterpaper]{article}

\usepackage[pagenumbers]{cvpr} % To force page numbers, e.g. for an arXiv version

\usepackage{amsmath}
\usepackage{amssymb}
\usepackage{amsfonts}
\usepackage{mathabx}

\usepackage[normalem]{ulem}
\usepackage[table]{xcolor}   % provides \cellcolor (loads colortbl)

\definecolor{tabgreen1}{HTML}{71AD8B} % First best
\definecolor{tabgreen2}{HTML}{B6D6B5} % Second best
\definecolor{tabgreen3}{HTML}{E5EFE0} % Third best

\colorlet{firstcolor}{tabgreen1}
\colorlet{secondcolor}{tabgreen2}
\colorlet{thirdcolor}{tabgreen3}

\newcommand{\best}{\cellcolor{firstcolor}}
\newcommand{\better}{\cellcolor{secondcolor}}

\usepackage{pifont}
\definecolor{cmarkgreen}{HTML}{2E8B57}
\definecolor{xmarkred}{HTML}{C0392B}

\usepackage{adjustbox}
\usepackage{colortbl}
\usepackage{pifont}
\usepackage{tipa}
\usepackage{cuted}      % full-width `strip' used by the teaser, see sec/0_teaser
\usepackage{afterpage}  % to restore \flushbottom after page 1

\newcommand{\RN}[1]{\uppercase\expandafter{\romannumeral #1}}

\definecolor{cvprblue}{rgb}{0.21,0.49,0.74}
\usepackage[pagebackref,breaklinks,colorlinks,allcolors=cvprblue]{hyperref}

\def\confName{CVPR}
\def\confYear{2027}

\newcommand{\ours}{DeCo} % Depth Corrector
\title{\ours: Training-Free Basis Maps for Depth Correction}

\author{
Ludvig Dillén$^{1, 2}$ \hspace{2em} Sebastian Cavada$^{1}$  \hspace{2em} Mårten Wadenbäck$^{3}$ \hspace{2em} Anders Heyden$^{1}$ \\
Michael Felsberg$^{3}$ \hspace{2em} Magnus Oskarsson$^{1}$ \hspace{2em} Viktor Larsson$^{1}$ \\
{\small $^1$Lund University \hspace{2em} $^2$KTH Royal Institute of Technology \hspace{2em} $^3$Linköping University} \\
}

\begin{document}
\maketitle
\begin{strip}
\vspace{-10pt}
\centering
\scalebox{0.91}
{
\clipbox{0pt 0pt 0pt {0.025\height}}{%
  \includegraphics[width=\textwidth]{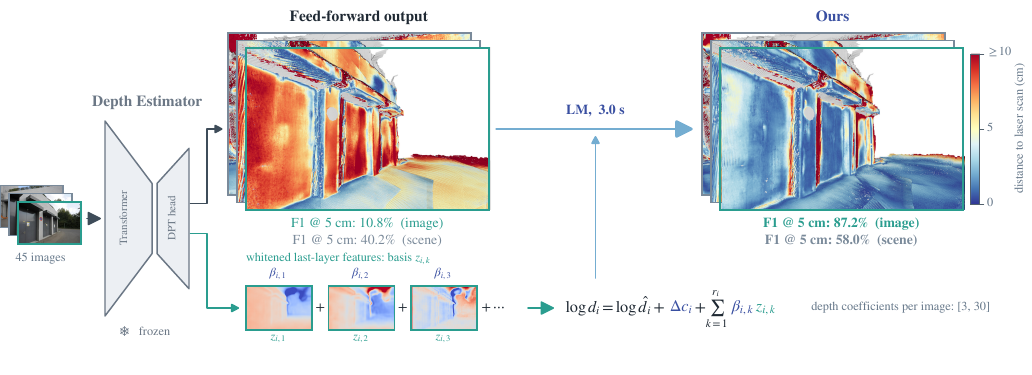}%
}
}
\vspace{-0pt}
\captionsetup{type=figure,font=small}
\caption{\textbf{Beyond affine depth alignment.} \ours{} represents spatially varying depth corrections using a low-rank basis extracted from a frozen depth network, without training a dedicated correction model. With few parameters per image, this representation supports joint refinement of depth and camera parameters within edge-alignment and bundle-adjustment pipelines using single- or multi-view depth predictions. On ETH3D, a median of four parameters per image improves scene-level F1 at 5\,cm from 40.2\% to 58.0\% in 3.0 seconds.
}
\label{fig:teaser}
\vspace{-8pt}
\end{strip}

\afterpage{\flushbottom}
\begin{abstract}
Feed-forward models can now predict dense depth directly from images, either from a single image (monodepth) or multiple views (feed-forward reconstruction).
While robust, the predicted depth maps are not always multi-view consistent. The common approach of correcting them with an affine transform per image is often insufficient as depth errors depend nonlinearly on depth and vary across image regions.
Alternatives either refine the depth densely, with millions of parameters per image, or train a dedicated network to predict a low-dimensional depth basis.
We show that such a basis can instead be extracted from off-the-shelf depth networks without any training.
Since these networks typically predict log depth as a linear combination of the features entering their last layer, dimensionality reduction on these features yields a compact, spatially varying depth parameterization, which we call \ours.
We evaluate \ours~on depth completion using several monodepth models and integrate it into EPO, MP-SfM, and BLASt3R, improving depth accuracy with only a few parameters per image. The code is available at \href{https://github.com/LudvigDillen/DeCo}{https://github.com/LudvigDillen/DeCo}.
\end{abstract}

\begin{figure*}[t]
  \centering
  \includegraphics[width=\textwidth]{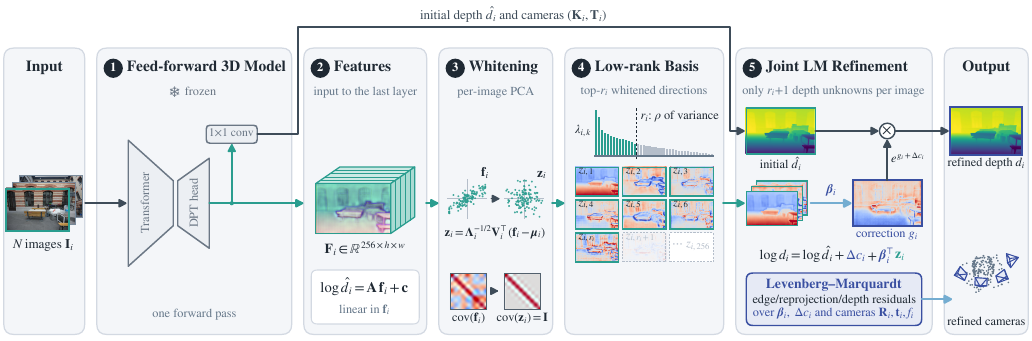}
  \caption{\textbf{Overview.} A frozen feed-forward 3D model predicts depth (and optionally cameras if multi-view). We take the features
  entering its last $1{\times}1$ layer, whiten them per image, and keep the top-$r_i$ principal
  directions as a basis $\{\mathbf{z}_{i,k}\}$. The log-depth correction is a weighted sum of these maps,
  $\boldsymbol{\beta}_i^{\top}\mathbf{z}_i+\Delta c_i$. A Levenberg--Marquardt solver optimises
  $\boldsymbol{\beta}_i$, $\Delta c_i$ and the cameras jointly over multi-view residuals.}
  \label{fig:overview}
\end{figure*}

\section{Introduction}
\label{sec:intro}

Monocular depth estimation~\cite{kong2026moge3finedetailmonoculargeometry,ye2026omnipoint,bhat2023zoedepth,depthanything3} and feed-forward multi-view reconstruction~\cite{wang2025vggt,wang2026vggtomega} can now predict dense depth directly from images, building on powerful priors learned from large datasets.
These models recover surface normals and local geometry reliably, but they fail at intra-image~\cite{xiangli2026honey} and inter-image~\cite{yu2025relative} scale consistency.

Learned depth predictions are nevertheless attractive as geometric priors, for example in relative pose estimation~\cite{yu2025relative,ding2025reposed}, Structure-from-Motion (SfM)~\cite{pataki2025mp,pataki2026vidmap,aung2026dgsfm}, and refinement of feed-forward reconstructions~\cite{d2026boosting}, in particular when multi-view constraints are weak or ambiguous.
Incorporating these predictions, however, requires reconciling their scale and local geometric errors with cross-view observations.
The most common approach is to assume that each depth map is correct up to a scale or an affine transformation ($a\hat d + b$), which is then estimated together with the other unknowns~\cite{yu2025relative,ding2025reposed,aung2026dgsfm}.

\begin{figure}[t]
    \centering
    \makebox[\linewidth][l]{%
    \hspace*{-4mm}%
    \includegraphics[width=0.99\linewidth]{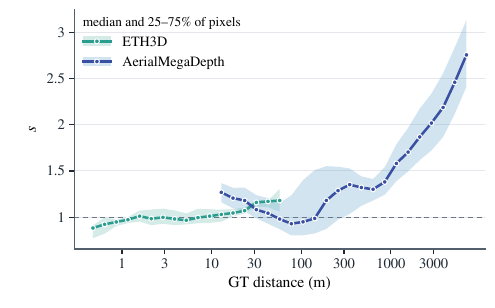}%
    }
    \caption{\textbf{Scale error between MoGe-3 and GT depth.}
    For every valid pixel, let $s = d_{\text{GT}} / d_{\text{MoGe}}$ be the scale needed to align MoGe-3 to either the laser-scan depth in ETH3D~\cite{eth3d:2017} or the MVS depth in AerialMegaDepth~\cite{vuong2025aerialmegadepth}, pooled over all ETH3D scenes (454 images) and the two test scenes of AMD (1185 images).
    }
    \label{fig:moge_scale_vs_distance}
\end{figure}

\begin{figure*}[t]
    \centering
    \includegraphics[width=0.93\textwidth]{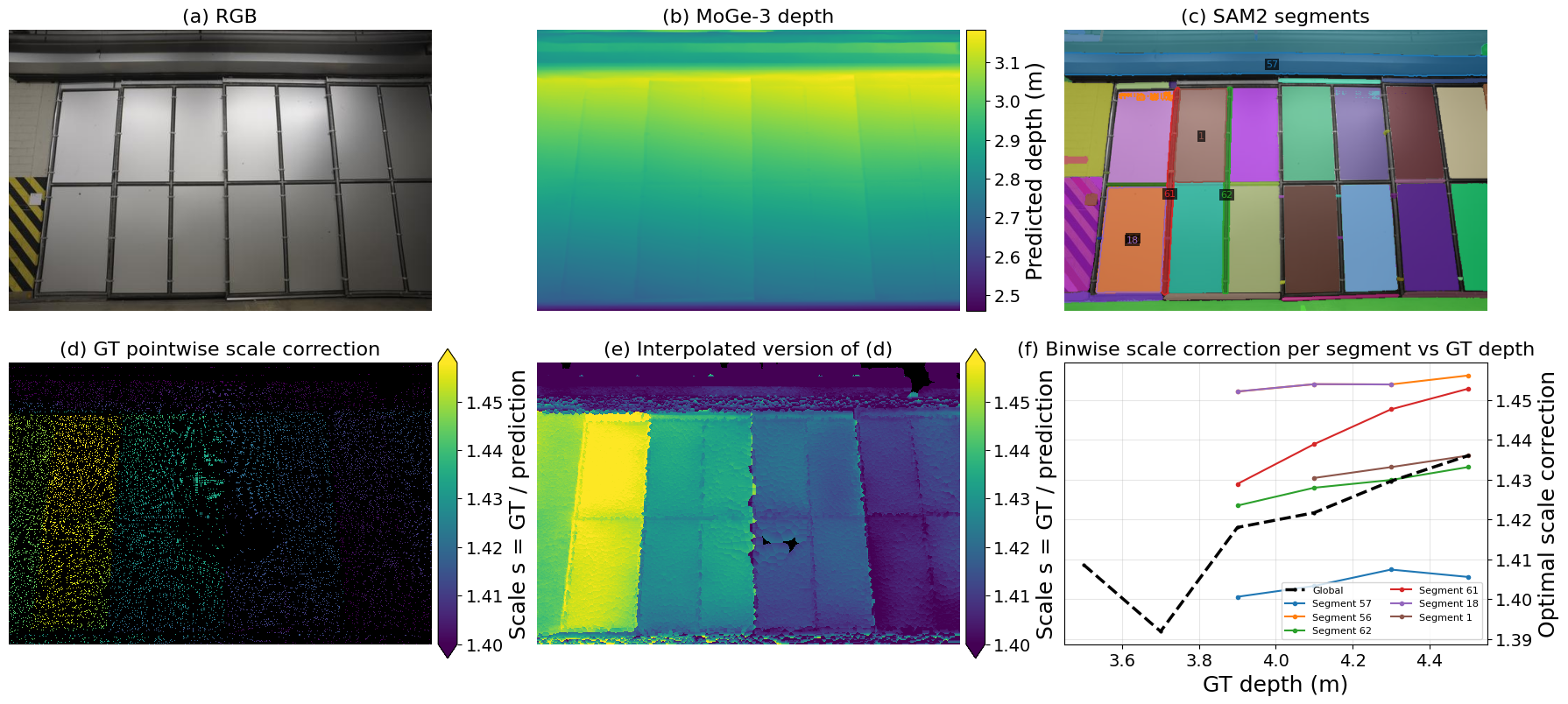}
    \caption{
    \textbf{Different image regions require different scale corrections.}
    The scale error of MoGe-3~\cite{kong2026moge3finedetailmonoculargeometry} varies both across and within image segments. We align MoGe-3 depth (b) to ETH3D laser-scan depth on a nearly planar wall. The required scale $s=d_{\text{GT}}/d_{\text{pred}}$, (d): measured pixels; (e): filled from the nearest GT pixel within 10~px, changes from panel to panel on the same wall, closely following the SAM2~\cite{ravi2025sam} segments in (c). Per-segment least-squares fits in each GT-depth bin (f) show that segments at the same depth need different scales, and that the scale still changes with depth within a segment. Colors in (d, e) are clipped to the 5th–95th percentile for display only. More examples in the Supplementary Materials \cref{sec:more_segment_error_examples}.
   }

    \label{fig:moge_scale_vs_distance_and_segments}
\end{figure*}

Recent work from Xiangli et al.~\cite{xiangli2026honey} argues that public datasets often do not contain long-range depth measurements, and thus learned depth estimators are biased toward depth compression (we also illustrate this in \cref{fig:moge_scale_vs_distance}).
These are non-linear effects, and the error of a depth map can therefore not be described by a single affine correction.
A second problem is the misalignment across image regions and depth discontinuities. This was identified by LASER~\cite{ding2026laser}, which applies different scale factors to different image segments. We observe that this arises in both single-view and multi-view depth estimation (see \cref{fig:moge_scale_vs_distance_and_segments} and additional examples in \cref{sec:more_segment_error_examples}).
Both observations show that we need to go beyond affine alignment (see \cref{fig:teaser}).

At the other extreme, methods such as EPO~\cite{d2026boosting} and MP-SfM~\cite{pataki2025mp} refine the depth maps densely, either with a per-pixel scale and shift or with a full depth map constrained by monocular depth and normal priors.
These parameterizations are very expressive, but also highly overparametrized, with up to millions of unknowns per image and no spatial prior beyond what the regularization provides.
Between these extremes, BLASt3R~\cite{leroy2026blast3r} trains a network to predict a basis of depth correction maps and optimizes only their coefficients during bundle adjustment (BA), similar to earlier learned dense SLAM/SfM methods~\cite{bloesch2018codeslam,tang2019ba,czarnowski2020deepfactors,persson2021parameterization}.
This drastically reduces the number of parameters per image, but requires training the networks specifically to allow the parameterization.
In this paper, we show that a similar depth basis can be extracted from many off-the-shelf monodepth estimators and feed-forward reconstruction models, without any training.
Our approach builds on the observation that these networks typically end in a linear layer that maps a dense feature map to log-depth.
In the forward pass, the predicted log-depth is thus an affine function of the feature channels, and correcting the weights of this last layer is equivalent to adding a linear combination of the feature maps to the predicted log-depth.
The feature maps are high-dimensional and strongly correlated, but by applying dimensionality reduction to them for each image, we obtain a low-dimensional parameterization of the depth correction with only a few parameters per image.
Since the basis is derived from the network's own features, the corrections vary spatially and follow the structure that the network has already learned to represent.
We call our method \ours: Depth Corrector.
For an overview of our method, see \cref{fig:overview}.

Our main contributions are as follows:
\begin{enumerate}[label=(\roman*), topsep=0pt]
    \item We show that the last-layer features of off-the-shelf monodepth and feed-forward reconstruction networks yield a low-rank depth basis without any training, and propose \ours, a depth parametrization built on this basis that can be used for depth and pose refinement.

    \item We evaluate the basis through sparse depth completion with several monodepth models, and demonstrate that \ours~can be integrated into edge-based refinement, incremental SfM, and bundle adjustment.

    \item We analyze the design choices underlying our method through ablations of the optimizer, basis rank, rank-selection strategy, and residual terms.
\end{enumerate}

\section{Related Work}

\paragraph{Learned depth estimation.}
Monocular depth estimation aims to predict dense depth from a single image.
Recent progress has been driven by increasingly diverse and large-scale supervision.
MiDaS~\cite{Ranftl2022} enabled training across datasets with heterogeneous depth annotations, while Depth Anything and its successors expanded this approach through large-scale pseudo-labeling and synthetic depth supervision~\cite{yang2024depthanythingunleashingpower, yang2024depthv2, depthanything3}.
Methods such as ZoeDepth~\cite{bhat2023zoedepth}, UniDepthV2~\cite{piccinelli2025unidepthv2}, MoGe-2~\cite{wang2025moge2}, and MoGe-3~\cite{kong2026moge3finedetailmonoculargeometry} further combine learned geometric priors with metric supervision to predict absolute depth.
In the multi-view setting, DUSt3R~\cite{wang2024dust3r} showed that large transformer-based architectures can directly predict dense 3D geometry from pairs of images.
VGGT~\cite{wang2025vggt} and its more recent variant VGGT-$\Omega$~\cite{wang2026vggtomega} extend this to an arbitrary number of images, while additionally predicting the camera parameters.

However, as discussed in \cref{sec:intro}, the predicted depths are not always consistent in scale, with distant structures collapsing towards the camera~\cite{xiangli2026honey} and different scene layers receiving different scales~\cite{ding2026laser}.

\paragraph{Multi-view depth correction.}

Methods that use learned depth as a geometric prior differ mainly in how the predicted depth is corrected.
For relative pose estimation, Yu~\etal~\cite{yu2025relative} and RePoseD~\cite{ding2025reposed} model each depth map up to an unknown scale or affine transformation.
DGSfM~\cite{aung2026dgsfm} extends this to global SfM by estimating a single scale per depth map, robustly averaging the pairwise scale ratios from RePoseD in log space, and uses the scaled depth maps to initialize the reconstruction.
For streaming reconstruction, LASER~\cite{ding2026laser} aligns predictions across consecutive temporal windows and image segments.
MP-SfM~\cite{pataki2025mp} combines depth and normal priors with multi-view constraints through uncertainty-aware estimation, and refines a full depth map per image using normal integration.
EPO~\cite{d2026boosting} instead refines feed-forward reconstructions through cross-view edge alignment.
It backprojects image edges using predicted depths and optimizes their alignment using distance transform fields, avoiding explicit feature tracks.
EPO parameterizes depth updates through an affine correction at each sampled pixel, $d = a\hat{d} + b$.
EPO and MP-SfM thus represent the dense end of the spectrum described in \cref{sec:intro}, and we integrate \ours~into both frameworks in \cref{sec:integration}.

\paragraph{Compact depth representations.}
Learned dense SLAM and SfM methods have long used compact depth representations that can be optimized jointly with the camera poses~\cite{bloesch2018codeslam,tang2019ba,czarnowski2020deepfactors,persson2021parameterization}.
CodeSLAM~\cite{bloesch2018codeslam} and DeepFactors~\cite{czarnowski2020deepfactors} decode depth from a low-dimensional latent code conditioned on the image, while BA-Net~\cite{tang2019ba} and BLASt3R~\cite{leroy2026blast3r} predict a set of basis maps whose linear combination is optimized in bundle adjustment.
\ours~is closest to the latter, but the basis is not learned for this purpose but instead taken from the last layer of a frozen depth network.

\section{Extracting a Basis for Depth Correction}
\label{sec:method}
\label{sec:method:basis}
In this section, we describe how a low-rank depth basis is extracted from the last layer of a depth network.
In \cref{sec:integration}, we then describe how the basis is integrated into different depth alignment frameworks.

\subsection{Correcting the Last Layer}
\label{sec:method:decoder}
Consider a network that predicts a depth map $\hat d_i$ for an image $I_i$, either from the image alone (monodepth) or jointly with other images (feed-forward reconstruction).
Many such networks end in an affine layer.
On an $h \times w$ grid of cells $(u,v)$, it maps a feature $\mathbf{f}\in\mathbb{R}^{C}$ to the log-depths of the cell's $k$ pixels,
$\boldsymbol{\ell} = \mathbf{A}\mathbf{f} + \mathbf{c}$, $\mathbf{A}\in\mathbb{R}^{k\times C}$.\footnote{If the network instead decodes linear depth, the same construction applies, with an additive rather than multiplicative correction.}
We keep the features fixed and correct this layer per image.
A full correction has $kC+k$ unknowns.
Since the $k$ outputs of a cell see the same feature, we share the correction across them and interpolate it bilinearly between cells:
\begin{equation}\label{eq:refine}
  \log d_i(\mathbf{p}) = \log \hat d_i(\mathbf{p}) + \Delta\mathbf{a}_i^\top \mathbf{f}_i(\mathbf{p}) + \Delta c_i,
\end{equation}
where $\mathbf{f}_i(\mathbf{p})$ is the feature map sampled bilinearly at pixel $\mathbf{p}$.
This gives $C+1$ unknowns per image.
The correction is zero at the network output, varies only in directions spanned by the network's own features, and is a positive factor applied to the depth.
$\Delta c_i$ alone is a per-image scale $e^{\Delta c_i}$.
The correction is also linear in the unknowns, so its Jacobians are exact and cheap.

In the paper, we evaluate with the multi-view feed-forward model VGGT-$\Omega$~\cite{wang2026vggtomega} and the monodepth models DA3-Mono~\cite{depthanything3}, UniDepthV2~\cite{piccinelli2025unidepthv2}, and MoGe-2~\cite{wang2025moge2}, but the construction can be extended to other depth estimators as well.
As an example, the dense head of VGGT-$\Omega$ ends in an affine layer that, on its quarter-resolution grid, maps a feature $\mathbf{f}\in\mathbb{R}^{256}$ to the log-depths of the cell's $4\times4$ pixels.
A full correction then has $16\cdot256+16 = 4112$ unknowns, while \cref{eq:refine} has $257$.

\subsection{Whitened Feature Basis}
Write the spatially varying part of the log-depth correction of image $i$ at cell $(u,v)$ as
\begin{equation}
  g_i(u,v) = \Delta\mathbf{a}_i^\top\hat{\mathbf{f}}_{i, uv},
\end{equation}
where $\hat{\mathbf{f}}_{i, uv}=\mathbf{f}_{i,uv} - \boldsymbol{\mu}_i$ and $\boldsymbol{\mu}_i$ is the mean feature of image $i$ (subtracting it only moves the constant $\Delta\mathbf{a}_i^\top\boldsymbol{\mu}_i$ into $\Delta c_i$).
The raw channels can have very different magnitudes and be strongly correlated.
We therefore express the centered features in an orthonormal basis of principal directions, in which the coordinates are uncorrelated, and the directions can be ranked by how much of the image's feature variation they explain.
Define $\langle \mathbf{b} \rangle = \frac{1}{hw}\sum_{n=1}^{hw}b_n$.
Let
\begin{equation}
  \boldsymbol{\Sigma}_i = \langle \hat{\mathbf{f}}_{i, uv}\hat{\mathbf{f}}_{i, uv}^\top\rangle
  = \mathbf{V}_i \boldsymbol{\Lambda}_i \mathbf{V}_i^\top
\end{equation}
be the feature covariance of image $i$ and its eigendecomposition with $\mathbf{V}_i$ orthogonal, since $\boldsymbol{\Sigma}_i$ is real symmetric.
We get the whitened features and their coefficients
\begin{align}
  \mathbf{z}_{i,uv} &= \boldsymbol{\Lambda}_i^{-1/2} \mathbf{V}_i^\top \hat{\mathbf{f}}_{i, uv}\in \mathbb{R}^{C}, \\
  \boldsymbol{\beta}_i &= \boldsymbol{\Lambda}_i^{1/2}\mathbf{V}_i^\top \Delta\mathbf{a}_i \in \mathbb{R}^{C}.
\end{align}
This gives that $\mathbf{z}_{i, uv}$ have zero mean and identity covariance over the image, $\langle {\mathbf{z}}_{i}{\mathbf{z}}_{i}^\top\rangle = \mathbf{I}$, with two consequences,
\begin{align}
  \langle \mathbf{g}_i \rangle &= 0, \\
  \langle \mathbf{g}_i\odot\mathbf{g}_i \rangle &= \boldsymbol{\beta}_i^\top \langle {\mathbf{z}}_{i}{\mathbf{z}}_{i}^\top\rangle\boldsymbol{\beta}_i = \lVert\boldsymbol{\beta}_i\rVert^2,
\end{align}
since $g_i(u,v) = \Delta\mathbf{a}_i^\top\hat{\mathbf{f}}_{i, uv} = \boldsymbol{\beta}_i^\top\mathbf{z}_{i, uv}$.
So $\boldsymbol{\beta}_i$ only changes the \emph{shape} of the depth map (its mean log-correction is zero), while $\Delta c_i$ alone carries the per-image log-scale.

\subsection{Low-rank Feature Basis}\label{sec:low-rank-feat-basis}
Whitening gives every feature direction the same effect on the log-depth correction, including the many directions that explain little of the image's feature variation.
We therefore propose two ways to reduce the unknowns while keeping most of the feature variance.
1) We keep a fixed number of principal directions (ranked by the eigenvalues).
2) We keep only the fewest leading directions that explain a fraction $\rho\in(0,1]$ of the variance,
\begin{equation}
  r_i = \min\Big\{ k : \sum_{j=1}^{k} \lambda_{i,j} \ge \rho \sum_{j=1}^{C} \lambda_{i,j} \Big\},
\end{equation}
where $\lambda_{i,1} \ge \lambda_{i,2} \ge \dots$ are the eigenvalues of $\boldsymbol{\Sigma}_i$, and use the leading $r_i$ eigenvectors and their eigenvalues in the whitening.
An image whose features are dominated by a few directions thus gets few unknowns, while a more complex image gets more.
$\rho = 1$ recovers \cref{eq:refine}, and fixing $r_i = 0$ leaves only the per-image scale.
The model for image $i$ is
\begin{equation}\label{eq:model}
  \log d_i(\mathbf{p}) = \log \hat d_i(\mathbf{p}) + \boldsymbol{\beta}_i^\top \mathbf{z}_i(\mathbf{p}) + \Delta c_i,
\end{equation}
with $\mathbf{z}_i(\mathbf{p}) = \sum_{u,v} b_{uv}(\mathbf{p})\, \mathbf{z}_{i,uv}$ the whitened features interpolated bilinearly ($b_{uv}(\mathbf{p}) \ge 0$), and $r_i + 1$ unknowns per image.
Stacking the feature-weighting unknowns as well as the feature basis of image $i$ gives
\begin{equation}
  \boldsymbol{\theta}_i = \begin{bmatrix} \boldsymbol{\beta}_i \\ \Delta c_i \end{bmatrix}
  \in \mathbb{R}^{r_i+1},
  \quad
  \boldsymbol{\phi}_i(\mathbf{p}) = \begin{bmatrix} \mathbf{z}_i(\mathbf{p}) \\ 1 \end{bmatrix}
  \in \mathbb{R}^{r_i+1},
\end{equation}
and the refined log-depth on the grid is linear in $\boldsymbol{\theta}_i$,
\begin{equation}
  L_i(\mathbf{p}) := \log d_i(\mathbf{p})
  = \log \hat d_i(\mathbf{p}) + \boldsymbol{\theta}_i^\top \boldsymbol{\phi}_i(\mathbf{p}).
\end{equation}
Both $\log \hat d_i$ and $\boldsymbol{\phi}_i$ are fixed, so they are precomputed once.

The basis uses internal features of the depth network to guide spatially varying corrections.
Examples of the basis are shown in \cref{fig:overview}, and more visualizations are given in \cref{suppl:vis}.
This low-dimensional basis of the depth map captures the deformations that could be obtained by fine-tuning the last layer of the network.

\section{\ours{} in Depth Alignment Frameworks}
\label{sec:integration}
To integrate the basis into an existing refinement framework, we replace the framework's depth variables with $\boldsymbol{\theta}_i$ and keep its residuals.
The network predictions and feature bases remain fixed, and depth corrections are initialized to zero.
We detail the integration into EPO~\cite{d2026boosting}, and briefly describe MP-SfM~\cite{pataki2025mp} and BLASt3R~\cite{leroy2026blast3r}, which follow the same pattern, as well as sparse depth completion.

\subsection{Edge-based Pose and Depth Refinement (EPO)}
EPO~\cite{d2026boosting} refines feed-forward reconstructions through cross-view edge alignment.
It backprojects image edges using the depths and optimizes their alignment using distance transform fields, avoiding explicit feature tracks.
EPO parameterizes depth updates through an affine correction at each sampled pixel, $d = a\hat{d} + b$, which we replace with \cref{eq:model}.

Given $N$ images $\{I_i\}_{i=1}^{N}$, we seek to refine their predicted depth maps, camera poses, and focal lengths.
For each image $i$, we assume an initial positive depth map $\hat d_i$, camera intrinsics $\mathbf{K}_i$ (which may be shared across cameras), and a world-to-camera pose $\mathbf{T}_i = (\mathbf{R}_i,\mathbf{t}_i)$.
We also optimize camera parameters
\begin{equation}
  \boldsymbol{\xi}_i = \begin{bmatrix} \boldsymbol{\chi}_i \\ \boldsymbol{\omega}_i \end{bmatrix} \in \mathbb{R}^6,
  \qquad
  \gamma_i = \log f_i,
\end{equation}
giving the complete set of optimization variables as $\boldsymbol{\Omega}=\{\boldsymbol{\Omega}_i\}_{i=1}^N$ with $\boldsymbol{\Omega}_i = [\boldsymbol{\theta}_i;\boldsymbol{\xi}_i;\gamma_i]\in\mathbb{R}^{r_i+8}$. See \cref{suppl:cam_prel} for how cameras are updated in LM.

\paragraph{Edge (DTF) residual.}
Let $\mathcal{E}_i$ be the edge pixels detected in image $i$ at image resolution and $\mathrm{DTF}_j(\mathbf{q})$ the Euclidean distance from the projected point $\mathbf{q}$ to the nearest edge of image $j$, interpolated bilinearly.
An edge pixel $\mathbf{p} \in \mathcal{E}_i$ is lifted with its corrected depth, $d_i(\mathbf{p}) = \hat d_i(\mathbf{p}) \exp\big(\boldsymbol{\theta}_i^\top \boldsymbol{\phi}_i(\mathbf{p})\big)$.
It is then mapped to $\mathbf{q}$, and the residual is the distance of its projection to the nearest edge of image $j$,
\begin{equation}\label{eq:epo-dtf-residual}
  e^{\mathrm{dt}}_{ij}(\mathbf{p}) = \mathrm{DTF}_j(\mathbf{q}), \qquad \mathbf{p} \in \mathcal{E}_i .
\end{equation}

\paragraph{Objective function.}
For our experiments, we use the EPO optimization objective over our parameters 
\begin{equation}\label{eq:epo-objective}
  E(\boldsymbol{\Omega}) = \frac{w_{\mathrm{dt}}}{|\mathcal{C}^{\mathrm{dt}}|}
  \sum_{(i,j,\mathbf{p})\in\mathcal{C}^{\mathrm{dt}}}
  h_\delta\bigl(\min(e^{\mathrm{dt}}_{ij}(\mathbf{p}),\tau_{\mathrm{dt}})\bigr),
\end{equation}
where $\mathcal{C}^{\mathrm{dt}}$ contains the valid projected samples, \ie, the triples $(i,j,\mathbf{p})$ of a directed pair and a source sample whose projection into image $j$ is valid.
For the edge residuals, we use a per-residual clamp at $\tau_{\mathrm{dt}}$ followed by a Huber loss,
\begin{equation}
  h_\delta(e)=\begin{cases}\tfrac12 e^2, & e\le\delta,\\ \delta\,(e-\tfrac12\delta), & e>\delta,\end{cases}
\end{equation}
with $\delta = 1$\,px (EPO) and $\delta = 0.75$\,px (\ours).
The cutoff $\tau_{\mathrm{dt}}$ decreases over the outer iterations from $10$ to $6$\,px (EPO) and from $10$ to $1.5$\,px (\ours).
In contrast to EPO, which only parameterizes the depth at the edge pixels, we recover full depth maps even if supervised only at sparse points.
This allows for depth consistency (for points sampled anywhere) and normal preservation (the normals of the predicted initial point cloud are often accurate) residuals to be used.
Further discussion can be found in \cref{suppl:LM}.

\begin{table*}[t]
\centering
\caption{\textbf{Multi-view feed-forward depth refinement.} 
For EPO, dense depth is the initial depth lifted from the optimized poses with its refined edge depths written in, or completed with Any2Full~\cite{zhou2026any} (as implemented in the official EPO code), whose time is included. Times (in seconds) are measured on one A100 40\,GB. Timings for VGGT-$\Omega$ are excluded because they are shared across all methods.}
\label{tab:comparison_eth3d_scannetpp_amd}
\small
\setlength{\tabcolsep}{2pt}
\makebox[\textwidth][c]{%
\begin{tabular}{@{}l *{6}{c} @{\hspace{10pt}} *{6}{c} @{\hspace{10pt}} *{6}{c}@{}}
\toprule
& \multicolumn{6}{c}{\textbf{ETH3D}}
& \multicolumn{6}{c}{\textbf{ScanNet++}}
& \multicolumn{6}{c}{\textbf{AerialMegaDepth}} \\
\cmidrule(lr){2-7} \cmidrule(lr){8-13} \cmidrule(l){14-19}
& \textbf{Pose} & \multicolumn{4}{c}{\textbf{Depth F1} (\%)} &
& \textbf{Pose} & \multicolumn{4}{c}{\textbf{Depth F1} (\%)} &
& \textbf{Pose} & \multicolumn{4}{c}{\textbf{Depth F1} (\%)} & \\
\cmidrule(lr){2-2}   \cmidrule(lr){3-6}
\cmidrule(lr){8-8}   \cmidrule(lr){9-12}
\cmidrule(lr){14-14} \cmidrule(lr){15-18}
\textbf{Method}
& 5$^\circ$ & 2\,cm & 5\,cm & 10\,cm & 20\,cm & \textbf{Time}
& 5$^\circ$ & 2\,cm & 5\,cm & 10\,cm & 20\,cm & \textbf{Time}
& 5$^\circ$ & 0.5\,m & 1\,m & 2\,m & 5\,m & \textbf{Time} \\
\midrule
VGGT-$\Omega$
& 66.3 & \better{24.0} & 53.4 & 72.8 & 84.6 & --
& {47.8} & 48.8 & 68.5 & 77.0 & 86.7 & --
& 70.9 & 23.9 & 47.2 & 71.8 & \better{90.2} & -- \\
VGGT-$\Omega$ + BA
& \best{84.6} & {23.5} & \better{55.2} & \better{75.7} & \better{85.8} & 90.8
& \better{67.2} & {53.5} & {83.5} & {93.7} & {97.9} & 93.5
& {77.8} & 23.6 & 42.0 & 59.8 & 79.0 & 169.4 \\
EPO
& {78.2} & 21.4 & {54.4} & {74.9} & {85.2} & \best{1.9}
& \best{87.6} & \better{60.4} & \better{89.6} & \best{97.3} & \best{99.4} & \best{5.0}
& \better{86.5} & {30.2} & {52.5} & {72.3} & {89.3} & \better{5.9} \\
EPO + Any2Full
& {78.2} & 19.3 & 48.5 & 68.6 & 80.7 & {6.6}
& \best{87.6} & 50.9 & 78.2 & 90.4 & 96.3 & {24.6}
& \better{86.5} & \better{33.5} & \better{55.4} & \better{74.2} & 89.2 & {30.3} \\
\ours~(ours)
& \better{79.3} & \best{26.1} & \best{58.8} & \best{76.4} & \best{86.4} & \better{2.5}
& \best{87.6} & \best{67.5} & \best{90.2} & \better{96.9} & \better{99.2} & \better{5.1}
& \best{87.8} & \best{38.6} & \best{62.1} & \best{79.6} & \best{91.6} & \best{5.0} \\
\bottomrule
\end{tabular}%
}
\vspace{-3pt} % extra space below the table
\end{table*}

\paragraph{Levenberg--Marquardt optimization.}
The low-rank depth parameterization enables us to replace
the AdamW~\cite{adamw:2019} optimizer used in EPO with the second-order Levenberg--Marquardt (LM)~\cite{levenberg1944method,marquardt1963algorithm} method as we only have $r_i+8$ coefficients per image.
LM forms the Gauss–Newton system over all residuals in every iteration, so its cost per iteration grows with the number of view-graph pairs, quadratically in the number of images for dense graphs, whereas Adam's cost per step is fixed by its batch of 1024 pairs.
When all pairs fit in one batch, we use the more accurate and efficient LM optimizer to converge in tens rather than thousands of steps. Otherwise, we fall back to using Adam.
At each iteration, we linearize the residuals and solve
\begin{equation}
    \left(\mathbf{J}^{\top}\mathbf{W}\mathbf{J}
    + \mu\mathbf{D}\right)\boldsymbol{\delta}
    = -\mathbf{J}^{\top}\mathbf{W}\mathbf{e},
\end{equation}
where $\mathbf{e}$ is the residual vector, $\mathbf{J}$ its Jacobian, $\mathbf{W}$ contains the residual weights, and $\mathbf{D}=\operatorname{diag}(\mathbf{J}^{\top}\mathbf{W}\mathbf{J})$.
We accept updates that decrease the robust objective and adapt the damping $\mu$ according to a gain ratio.
We refine camera poses and log-focal lengths jointly with depth, updating poses on $\mathrm{SE}(3)$.
We fix one reference pose and its log-scale correction to remove the global gauge freedoms.
In the Gauss--Newton model, iteratively reweighted least-squares weights are used to get the required least-squares objective.
We leave all derivations to \cref{suppl:LM}.

\subsection{Incremental SfM (MP-SfM)}
\label{sec:integration:mpsfm}
MP-SfM~\cite{pataki2025mp} is a depth-guided incremental reconstruction system.
Their method alternates bundle adjustment and depth map refinement, where each depth is a free parameter regularized with normal integration.
We remove their depth refinement step and integrate \ours~directly into the bundle adjustment, optimizing poses, 3D points, and depth basis parameters jointly.
Following the MP-SfM implementation, the depth residual compares log-depths,
\begin{equation}\label{eq:mpsfm-depth}
  E_{\mathrm{depth}} = \sum_{i}\sum_{(j,k)\in\mathcal{O}_i}
  \rho_{\mathrm{reg}}\bigg(\frac{\big(\log z_{ik} - \log d_i(\mathbf{x}_j)\big)^2}{\sigma_{ij}^2}\bigg),
\end{equation}
where $\mathcal{O}_i$ contains the pairs of keypoints $\mathbf{x}_j$ in image $i$ and their 3D points $\mathbf{X}_k$, $z_{ik} = \mathbf{e}_z^\top(\mathbf{R}_i\mathbf{X}_k + \mathbf{t}_i)$ is the depth of $\mathbf{X}_k$ in camera $i$, $\sigma_{ij}$ is the relative uncertainty of the depth prior, and $\rho_{\mathrm{reg}}$ is the Cauchy loss.
This term and a ridge term are added to the reprojection error.
We use a fixed rank $r$, and with only $r+1$ unknowns per image, the depth parameters can be optimized jointly with the poses and points, without alternating optimization.

\subsection{BA with a Depth Basis (BLASt3R)}
BLASt3R~\cite{leroy2026blast3r} predicts a learned basis of depth correction channels whose coefficients are optimized during BA.
This formulation provides a natural setting for evaluating \ours.
We replace BLASt3R's learned depth basis with a compact basis derived from frozen VGGT-$\Omega$~\cite{wang2026vggtomega} features extracted independently from each image, while retaining its tracks and optimization framework.
This allows us to assess whether features learned without explicit supervision for depth correction can support geometric refinement.

\subsection{Sparse Depth Completion}
The simplest use of the basis is to fit it to $K$ sparse depths $d^{*}_k$ measured at pixels $\mathbf{p}_k$ of a single image, \eg, by a LiDAR or from SfM points.
We estimate $\boldsymbol{\theta}_i = (\boldsymbol{\beta}_i, \Delta c_i)$ by minimizing $\sum_{k} h\big(\log d_i(\mathbf{p}_k) - \log d^{*}_k\big) + \frac{\lambda}{2}\lVert\boldsymbol{\beta}_i\rVert^2$ with LM, where $h$ is a Huber loss ($\lambda=10$ is used), and apply the fitted correction at every pixel.
\begin{figure*}
    \centering
    \includegraphics[width=0.93\textwidth]{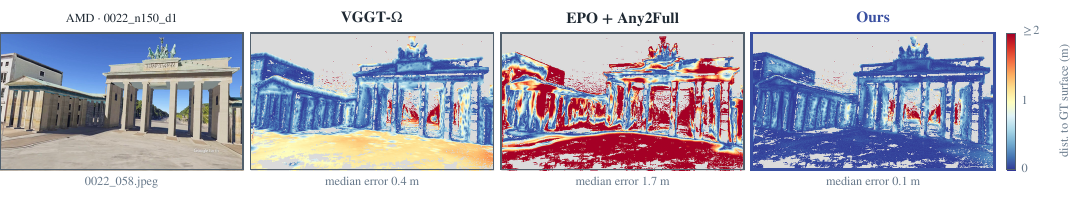}
    \caption{\textbf{Depth map errors.} Randomly sampled depth error maps from AerialMegaDepth~\cite{vuong2025aerialmegadepth} highlighting improvements for our multi-view method. See \cref{suppl:vis-depth-error-map-multi} for additional examples.}
    \label{fig:corr-depth-map-single}
\end{figure*}

\section{Results and Discussion}
In this section, we start by showing how \ours~can be integrated into EPO~\cite{d2026boosting} as a smooth low-dimensional depth corrector in multi-view refinement (\cref{sec:results:depth}). Next, we insert our basis into MP-SfM's~\cite{pataki2025mp} incremental reconstruction framework (\cref{sec:results:sfm}). Subsequently, we replace BLASt3R's~\cite{leroy2026blast3r} learned depth basis with ours in a monocular depth setting (\cref{sec:results:blast3r}). Then, we demonstrate that~\ours\ can easily work with various MDEs for the simple task of depth completion, beating affine correction in all cases (see~\cref{res:depth-completion}). Lastly, we ablate our method in the multi-view refinement setting (see~\cref{res:ablation}).

\paragraph{Datasets and Evaluation.}
The datasets we evaluate on are ETH3D~\cite{eth3d:2017}, ScanNet++~\cite{yeshwanth2023scannet++}, AerialMegaDepth~\cite{vuong2025aerialmegadepth}, and SMERF~\cite{duckworth2024smerf}. We use the area under the curve (AUC) at the maximum of the rotation and translation angles of the relative pose errors. For depth, we report F1 score (harmonic mean of completeness and accuracy) at multiple distance thresholds. Results are averaged over 13 ETH3D scenes, 20 ScanNet++ scenes, and 8 AerialMegaDepth sets of 150 images each taken from the two test scenes 0015 and 0022. For all experiments using VGGT-$\Omega$, we use the 1B-parameter 416-resolution checkpoint. \colorbox{firstcolor}{Best} and \colorbox{secondcolor}{second}-ranked results are highlighted.

\subsection{Alignment of Depth from Multi-view}
\label{sec:results:depth}
In \cref{tab:comparison_eth3d_scannetpp_amd}, the results for multi-view feed-forward depth refinement are given. For both pose and time, we are on par with or slightly better than EPO~\cite{d2026boosting}, while having significantly more accurate depth maps, especially at low thresholds. We generally have better poses than VGGT-$\Omega$ + BA while always having better depth and being 18--36 times faster.
For an example of the error maps of VGGT-$\Omega$, EPO+Any2Full, and \ours, see \cref{fig:corr-depth-map-single}.

\subsection{Alignment of Depth in Incremental SfM}\label{sec:results:sfm}
We integrate \ours~into MP-SfM~\cite{pataki2025mp} as described in \cref{sec:integration:mpsfm}, and compare to their dense depth refinement.
We consider the varying-overlap subsets on ETH3D~\cite{eth3d:2017} and SMERF~\cite{duckworth2024smerf} used for their evaluation~\cite{pataki2025mp}, with the main difference being that we replaced the depth estimator with MoGe-2 \cite{wang2025moge2}.
We report the average results of three runs.
The results are shown in \cref{tab:sfm}.
\ours-based optimization generally outperforms their dense refinement while optimizing far fewer parameters, and does not require alternating optimization. More results are in \cref{sec:full_experiments_results}.

\providecommand{\best}[1]{\textbf{#1}}
\providecommand{\better}[1]{\underline{#1}}

\begin{table}[t]
\centering
\caption{\textbf{Monocular depth refinement in MP-SfM.}
All rows run MP-SfM with SuperPoint+LightGlue~\cite{detone2018superpoint,lindenberger2023lightglue} and MoGe-2 depth, and differ only in
the depth refinement. We compare per-image scale, the dense refinement in MP-SfM and DeCo (16 basis maps).
Params/img is the number of depth unknowns per image.}
\label{tab:sfm}
\small
\setlength{\tabcolsep}{2.6pt}
\begin{tabular}{@{}l@{\hspace{6pt}}r@{\hspace{6pt}} cc @{\hspace{6pt}} cc @{\hspace{6pt}} cc @{\hspace{6pt}} cc@{}}
\toprule
& & \multicolumn{4}{c}{\textbf{ETH3D}} & \multicolumn{4}{c}{\textbf{SMERF}} \\
\cmidrule(lr){3-6} \cmidrule(l){7-10}
& & \multicolumn{2}{c}{$<$30\%} & \multicolumn{2}{c}{All}
& \multicolumn{2}{c}{Low} & \multicolumn{2}{c}{High} \\
\cmidrule(lr){3-4} \cmidrule(lr){5-6} \cmidrule(lr){7-8} \cmidrule(l){9-10}
& \smash{\rotatebox[origin=l]{90}{\scriptsize\shortstack[l]{Params. \\per image}}} & 1$^\circ$ & 5$^\circ$ & 1$^\circ$ & 5$^\circ$ & 1$^\circ$ & 5$^\circ$ & 1$^\circ$ & 5$^\circ$ \\
\midrule
Scale      & 1    & 53.2 & 77.4 & 70.6 & 87.2 & 5.5 & 25.1 & 33.6 & 63.0 \\
Dense      & 1.6M & \better{56.9} & \better{79.5} & \better{73.9} & \best{88.3} & \better{5.6} & \better{25.2} & \better{43.2} & \better{68.1} \\
DeCo       & 17   & \best{59.9} & \best{79.9} & \best{74.5} & \better{88.0} & \best{6.8} & \best{26.4} & \best{53.5} & \best{74.8} \\
\bottomrule
\end{tabular}
\vspace{-3pt} % extra space below the table
\end{table}

\subsection{Alignment of Depth from Single-view}\label{sec:results:blast3r}
We evaluate \ours~within BLASt3R’s~\cite{leroy2026blast3r} bundle adjustment framework, keeping the multi-view tracks fixed across all variants. BLASt3R parameterizes each image’s adjustable depth using learned multi-depth channels. In \ours, we replace its monocular depth predictor with VGGT-$\Omega$ and derive a low-rank correction basis from the features entering the final depth layer. This tests whether a depth predictor trained without dedicated adjustment channels can nevertheless provide an effective basis for depth refinement. 
For brevity, a compact subset of results is reported in \cref{tab:blast3r} using the same dataset splits as in \cref{sec:results:depth}.
Increasing the basis rank generally improves point-cloud F1 relative to our $r=0$ configuration, while incurring additional computational cost.
More details and results are shown in \cref{tab:blast3r-full-experiments} (supplementary).
These results demonstrate that features from a depth predictor trained without dedicated adjustment channels can support effective geometric refinement. By deriving the correction basis directly from internal features, \ours~can incorporate new depth predictors without training a dedicated multi-depth prediction head.
\begin{table}[t]
\centering
\caption{\textbf{Bundle adjustment with single-view depth.}
All rows use BLASt3R tracks and optimize affine log-depth parameters (0), plus
15 basis coefficients per image in rows marked (15).
We show that a basis extracted from an off-the-shelf network (VGGT-$\Omega$)
can be leveraged in the BLASt3R framework without training specifically for it,
and improves depth F1 over the affine-only baseline.
As the depth networks differ, absolute numbers are not directly comparable
between the two.
Time is the mean per scene on one A100 80\,GB.
More results are in \cref{sec:full_experiments_results}.}
\label{tab:blast3r}
\small
\setlength{\tabcolsep}{3pt}
\resizebox{\columnwidth}{!}{%
\begin{tabular}{@{}l *{4}{c} @{\hspace{8pt}} *{4}{c}@{}}
\toprule
& \multicolumn{4}{c}{\textbf{ETH3D}}
& \multicolumn{4}{c}{\textbf{ScanNet++}} \\
\cmidrule(lr){2-5} \cmidrule(lr){6-9}
& \textbf{Pose} & \multicolumn{2}{c}{\textbf{Depth F1 (\%)}}
& \textbf{Time}
& \textbf{Pose} & \multicolumn{2}{c}{\textbf{Depth F1 (\%)}}
& \textbf{Time} \\
\cmidrule(lr){3-4} \cmidrule(lr){7-8}
\textbf{Depth / rank}
& $1^\circ$ & 5\,cm & 20\,cm & (s)
& $1^\circ$ & 5\,cm & 20\,cm & (s) \\
\midrule
BLASt3R (0)
& 84.2 & 66.1 & 89.8 & 60.6
& 91.6 & 92.7 & 99.3 & 334.3 \\
BLASt3R (15)
& 83.9 & 72.3 & 92.0 & 69.0
& 91.0 & 95.1 & 99.5 & 376.1 \\
\midrule
VGGT-$\Omega$ (0)
& 84.2 & 64.1 & 88.8 & 42.2
& 91.6 & 86.0 & 98.8 & 265.3 \\
VGGT-$\Omega$ (15)
& 84.3 & 65.9 & 89.1 & 48.9
& 91.6 & 88.8 & 99.0 & 315.5 \\
\bottomrule
\end{tabular}%
}
\vspace{-3pt} % extra space below the table
\end{table}

\begin{table}[t]
\centering
\caption{\textbf{Fitting monodepth to sparse GT depth on ETH3D.}
Each method is fit to $K$ GT depths randomly sampled per image (\ours: 17 unknowns, affine: 2), or to all valid GT pixels (All pts.).
We report AbsRel (\%) on held-out pixels or all pixels for All pts.
UniDepth v2 and MoGe-2 are given the GT focal length. MoGe-2's correction acts on its log-depth before its recovered shift.
}
\label{tab:sparse_gt}
\small
\setlength{\tabcolsep}{2.0pt}
\begin{tabular}{@{}l@{\hspace{8pt}}cc@{\hspace{10pt}}cc@{\hspace{10pt}}cc@{}}
\toprule
& \multicolumn{2}{c}{$K=100$}
& \multicolumn{2}{c}{$K=500$}
& \multicolumn{2}{c}{All pts.} \\
\cmidrule(lr){2-3} \cmidrule(lr){4-5}  \cmidrule(lr){6-7}
\textbf{Model}
& Affine & \ours
& Affine & \ours
& Affine & \ours \\
\midrule
VGGT-$\Omega$~\cite{wang2026vggtomega} & 1.66 & \best{1.38} & 1.64 & \best{1.28} & 1.64 & \best{1.23} \\
DA3-Mono~\cite{depthanything3}      & 4.28 & \best{4.03} & 4.25 & \best{3.48} & 4.24 & \best{3.35} \\
UniDepth v2~\cite{piccinelli2025unidepthv2}   & 3.02 & \best{2.57} & 3.00 & \best{2.31} & 2.99 & \best{2.13} \\
MoGe-2~\cite{wang2025moge2}        & 2.84 & \best{2.07} & 2.81 & \best{1.90} & 2.81 & \best{1.83} \\
\bottomrule
\end{tabular}
\vspace{-3pt} % extra space below the table
\end{table}

\begin{figure*}[t]
    \centering
    \includegraphics[width=0.93\textwidth]{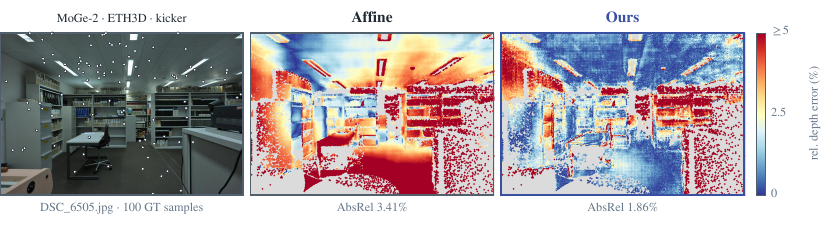}
    \caption{\textbf{Depth completion error map.} Depth error map after depth completion from $100$ samples using affine correction and \ours~on ETH3D~\cite{eth3d:2017} for the monocular depth estimator MoGe-2~\cite{wang2025moge2}. For additional examples, see \cref{suppl:vis-depth-error-map-mono}.}
    \label{fig:depth-completion-main}
\end{figure*}

\subsection{Depth Completion with Different Networks}\label{res:depth-completion}
We demonstrate that \ours~surpasses affine alignment for depth completion for multiple depth estimators:  VGGT-$\Omega$~\cite{wang2026vggtomega}, DA3-Mono~\cite{depthanything3}, UniDepth v2~\cite{piccinelli2025unidepthv2}, and MoGe-2~\cite{wang2025moge2}. Each depth estimator processes ETH3D images independently. 
Affine fits $a\hat d + b$ to the prediction $\hat d$.

We report
$\mathrm{AbsRel} = \frac{1}{|\mathcal{P}|}\sum_{p\in\mathcal{P}} |d_p - d^{*}_p| / d^{*}_p$ in \%, where $d$ is the fitted depth, $d^{*}$ is the GT depth, and $\mathcal{P}$ is the set of evaluation pixels.
\Cref{tab:sparse_gt} shows the outcome and \cref{fig:depth-completion-main} visualizes an example. For more examples, see \cref{suppl:vis-depth-error-map-mono}.

\subsection{Ablation Study}\label{res:ablation}
We perform an ablation study in the EPO framework (see \cref{tab:ours_ablation}).
We evaluate the contribution of individual design choices in \ours~on ETH3D, changing one component at a time.
Our default model uses LM when there are 1024 image pairs or fewer, and Adam otherwise. Thus, on ETH3D it defaults to LM on 12 scenes and Adam on 1. Furthermore, \ours~uses $\rho=0.95$, only DTF residuals, $\tau_\mathrm{dt}=1.5$\,px, $\tau_\mathrm{h}=0.75$\,px, and starts (as in EPO) by first optimizing only pose before jointly optimizing pose and depth. 

\paragraph{Optimizer.}
Clearly, using LM increases accuracy over Adam while costing more time. Our default version, however, retains most of the accuracy of LM, while being significantly faster.

\paragraph{Rank selection.}
Increasing the fixed basis rank improves pose accuracy, but its effect on depth quality depends on the evaluation threshold.
Among fixed-rank variants, $r=16$ achieves the highest F1 at 2\,cm, whereas $r=32$ further improves pose accuracy and F1 at the three coarser thresholds. Using all components yields the highest pose accuracy
(83.5\%), but reduces depth F1 at every threshold relative to $r=32$ and increases runtime from 2.5 to 7.0\,s. These results indicate that greater basis capacity benefits pose estimation without consistently improving depth quality.
We also evaluate adaptive rank selection, retaining enough components to explain a fraction $\rho$ of each image's channel variance. Increasing $\rho$ improves both pose accuracy and depth F1 at all thresholds, while increasing runtime.

\paragraph{Edge objective and schedule.} Using EPO's looser clamp and Huber thresholds instead of ours leads to worse metrics. We believe this is because we only have to fit around ten depth coefficients per image, causing it to suffice with less, but more accurate, supervision.

\begin{table}[t]
\centering
\caption{\textbf{Ablation on ETH3D} in EPO. 
Times are means over scenes (median of three runs), on an NVIDIA A100 40\,GB.}
\label{tab:ours_ablation}
\small
\setlength{\tabcolsep}{2pt}
\begin{tabular}{@{}l *{6}{c}@{}}
\toprule
& \textbf{Pose} & \multicolumn{4}{c}{\textbf{Depth F1} (\%)} & \\
\cmidrule(lr){2-2} \cmidrule(lr){3-6}
\textbf{Variant}
& 5$^\circ$ & 2\,cm & 5\,cm & 10\,cm & 20\,cm & \textbf{Time} (s) \\
\midrule
\ours
& 79.3 & 26.1 & 58.8 & 76.4 & 86.4 & 2.5 \\
\midrule
\multicolumn{7}{@{}l}{\textit{Optimizer}} \\
\addlinespace[2pt]
Adam
& 76.2 & 23.0 & 54.0 & 73.3 & 84.3 & 1.9 \\
LM
& 79.3 & 26.1 & 58.9 & 76.5 & 86.5 & 3.4 \\
\midrule
\multicolumn{7}{@{}l}{\textit{Basis rank (fixed)}} \\
\addlinespace[2pt]
$r=0$
& 76.6 & 24.9 & 57.4 & 75.3 & 85.4 & 2.1 \\
$r=1$
& 77.5 & 24.9 & 57.4 & 75.1 & 85.3 & 2.3 \\
$r=16$
& 80.2 & 26.1 & 59.1 & 77.1 & 86.7 & 2.3 \\
$r=32$
& 81.2 & 25.7 & 59.4 & 78.2 & 87.2 & 2.5 \\
$r=256$ (all)
& 83.5 & 23.6 & 57.4 & 76.9 & 87.1 & 7.0 \\
\midrule
\multicolumn{7}{@{}l}{\textit{Rank-selection strategy}} \\
\addlinespace[2pt]
Adaptive ($\rho=0.80$)
& 77.9 & 25.5 & 58.4 & 76.1 & 85.7 & 2.2 \\
Adaptive ($\rho=0.99$)
& 81.0 & 26.7 & 59.7 & 78.0 & 87.2 & 3.1 \\
\midrule
\multicolumn{7}{@{}l}{\textit{Edge objective and schedule}} \\
\addlinespace[2pt]
$\tau_\mathrm{dt}=6$\,px, $\tau_\mathrm{h}=1$\,px
& 77.2 & 22.8 & 54.7 & 73.8 & 85.1 & 2.5 \\
Depths free at start
& 79.7 & 25.2 & 58.4 & 77.5 & 87.3 & 2.4 \\
\bottomrule
\end{tabular}
\vspace{-3pt} % extra space below the table
\end{table}

\section{Conclusion}
We presented \ours{}, a compact representation for spatially varying depth correction in monocular depth and multi-view feed-forward reconstruction settings. By reusing features entering the final depth prediction layer, \ours~constructs an image-specific correction basis without additional training. Its low-dimensional parameterization supports joint optimization of depth and camera parameters within existing geometric refinement pipelines. Experiments on multi-view refinement, incremental SfM, bundle adjustment with monocular depth, and sparse depth completion demonstrate its applicability across settings, with improved depth accuracy and competitive camera estimation. 

\clearpage

\section*{LLM Usage Statement}
We used Claude AI (Anthropic), Claude Code (Anthropic), ChatGPT (OpenAI), and Codex (OpenAI) to assist with:
\begin{itemize}
    \item manuscript editing and proofreading,
    \item identifying and summarizing related work,
    \item generating and revising experimental code, and
    \item research methodology and experimental design.
\end{itemize}
The suggested literature was checked by the authors. All AI-assisted code changes were reviewed by at least one author, and the resulting implementations were validated through testing and experiments. The authors take full responsibility for the manuscript, method, code, claims, and experimental results.

\section*{Acknowledgments} This work was supported by the strategic research environment ELLIIT funded by the Swedish government, and the Wallenberg AI, Autonomous Systems and Software Program (WASP) funded by the Knut and Alice Wallenberg Foundation. The computations were enabled by the Berzelius resource provided by the Knut and Alice Wallenberg Foundation at the National Supercomputer Centre.

{
    \small
    \bibliographystyle{ieeenat_fullname}
    \bibliography{main}
}

\clearpage
\renewcommand{\thepage}{S\arabic{page}}
\appendix
\clearpage
\setcounter{page}{1}
\maketitlesupplementary

\section{Details on LM Optimization}\label{suppl:LM}

\subsection{Camera Preliminaries}\label{suppl:cam_prel}
Image $i$ has world-to-camera pose $\mathbf{T}_i = (\mathbf{R}_i, \mathbf{t}_i)$ and pinhole camera intrinsics $\mathbf{K}_i$ with focal length $f_i$ and principal point $\mathbf{o}_i$. The ray and the camera-space point of pixel (or subpixel) $\mathbf{p}$ are
\begin{equation}
  \mathbf{r}_i(\mathbf{p}) = \mathbf{K}_i^{-1} \tilde{\mathbf{p}},
  \qquad
  \mathbf{X}_i(\mathbf{p}) = d_i(\mathbf{p})\, \mathbf{r}_i(\mathbf{p}),
\end{equation}
where $\tilde{\mathbf{p}}$ is $\mathbf{p}$ in homogeneous coordinates. For a directed pair ($i\to j$) and pixel $\mathbf{p}\in I_i$, the point in camera $j$, its depth and projection are
\begin{align}\label{eq:y}
  \mathbf{Y}_j &= \mathbf{R}_{ij}\, \mathbf{X}_i(\mathbf{p}) + \mathbf{t}_{ij},
  \qquad
  z = \mathbf{e}_z^\top \mathbf{Y}_j,
  \\
  \mathbf{q}_j &= \pi_j(\mathbf{Y}_j) =
  \begin{bmatrix} f_j\, Y_{j, x} / z + o_{j,x} \\ f_j\, Y_{j, y} / z + o_{j,y} \end{bmatrix}.
\end{align}The relative pose
from camera $i$ to camera $j$ is
\begin{equation}
  \mathbf{R}_{ij} = \mathbf{R}_j \mathbf{R}_i^\top,
  \qquad
  \mathbf{t}_{ij} = \mathbf{t}_j - \mathbf{R}_{ij} \mathbf{t}_i .
\end{equation}
Poses are updated on the manifold by a left perturbation,
$\mathbf{T}_i \leftarrow \operatorname{Exp}(\boldsymbol{\xi}_i)\, \mathbf{T}_i$, and focal lengths additively in log space, $\gamma_i \leftarrow \gamma_i + \Delta\gamma_i$, \ie, $f_i \leftarrow \exp(\Delta\gamma_i)f_i$. The exponential map of
$\mathrm{SE}(3)$ is
\begin{equation}
\begin{aligned}
  \operatorname{Exp}(\boldsymbol{\xi}_i) &=
  \begin{bmatrix}
    \mathbf{R}(\boldsymbol{\omega}_i) & \mathbf{V}(\boldsymbol{\omega}_i)\,\boldsymbol{\chi}_i \\
    \mathbf{0}^\top & 1
  \end{bmatrix},\text{ with}
  \\
  \mathbf{R}(\boldsymbol{\omega}_i) &= \exp\big([\boldsymbol{\omega}_i]_\times\big),
  \\
  \mathbf{V}(\boldsymbol{\omega}_i) = \mathbf{I}
  + &\tfrac{1-\cos\lVert \boldsymbol{\omega}_i \rVert}{\lVert \boldsymbol{\omega}_i \rVert^2}[\boldsymbol{\omega}_i]_\times
  + \tfrac{\lVert \boldsymbol{\omega}_i \rVert-\sin\lVert \boldsymbol{\omega}_i \rVert}{\lVert \boldsymbol{\omega}_i \rVert^3}[\boldsymbol{\omega}_i]_\times^2 \\
  &= \mathbf{I} + \tfrac{1}{2}[\boldsymbol{\omega}_i]_\times + O(\lVert\boldsymbol{\omega}_i\rVert^2).
\end{aligned}
\end{equation}
Since $\mathbf{R}(\boldsymbol{\omega}_i) = \mathbf{I} + [\boldsymbol{\omega}_i]_\times + O(\lVert\boldsymbol{\omega}_i\rVert^2)$ (according to the Taylor expansion of the exponential map), its action on a point $\mathbf{X}\in\mathbb{R}^3$, to first order, is
\begin{equation}\label{eq:first-order-se3}
\begin{aligned}
  &\operatorname{Exp}(\boldsymbol{\xi}_i)\mathbf{X}
  = \mathbf{R}(\boldsymbol{\omega}_i)\,\mathbf{X} + \mathbf{V}(\boldsymbol{\omega}_i)\,\boldsymbol{\chi}_i
  \\
    &= \big(\mathbf{I} + [\boldsymbol{\omega}_i]_\times\big)\mathbf{X}
     + \big(\mathbf{I} + \tfrac12[\boldsymbol{\omega}_i]_\times\big)\boldsymbol{\chi}_i
     + O(\lVert\boldsymbol{\xi}_i\rVert^2)
  \\&=
  \mathbf{X} + \boldsymbol{\omega}_i\times\mathbf{X} + \boldsymbol{\chi}_i + O(\lVert\boldsymbol{\xi}_i\rVert^2),
  \end{aligned}
\end{equation}
where the term $[\boldsymbol{\omega}_i]_\times\boldsymbol{\chi}_i$ is second-order. For more details on this, see~\cite{sola2018micro}. The log-focal keeps $f_i > 0$. If it is known that the camera is shared across all images, then $\gamma$ is a single shared unknown.

\subsection{Additional Residuals}
Since our basis gives a correction over the full depth map, we can sample arbitrary points of the map. Here we suggest two additional residuals that could be used, namely a depth residual and a normal residual. These are not suitable for use in EPO, as their depth parametrization framework only refines depth at sampled locations, unlike \ours. Nevertheless, in \cref{sec:results:depth}, \ours~only uses the edge residual for isolating the effect of our proposed depth parametrization.

\subsubsection{The Depth-Consistency Residual}
Assume a 3D point is covisible from two cameras. Then, its depth expressed in each camera’s coordinate system should match the depth measured by that camera at the corresponding image location. With this idea in mind, a depth-consistency residual can be formed. Sample a point $\mathbf{p}$ in view $i$, lift it to 3D, change to the coordinate system of view $j$, and measure the depth. This is $z$ in \cref{eq:y}. Compare this with the depth in view $j$ at the corresponding image location $\mathbf{q}_j$. This gives the residual
\begin{equation}        \label{eq:lm-depth-residual}
    \begin{aligned}
  e_{ij}(\mathbf{p}) &= L_j(\mathbf{q}_j) - \log z, \\
  L_j(\mathbf{q}_j) &= \sum_{\mathbf{p}'} b_{\mathbf{p}'}(\mathbf{q}_j)\, L_j(\mathbf{p}'),
    \end{aligned}
\end{equation}
where the second row implements bilinear interpolation.
The depth and normal terms use the depth maps downsampled to 128\,px on the long side (the \emph{grid}). A sample is \emph{valid} if $z>0$ and the four grid pixels around $\mathbf{q}_j$ are valid and span at most $0.25$ in initial log-depth.

\subsubsection{The Normal Residual}
The local geometry of learned depth maps is often accurate, so we can also compare the normals of the deformed depth map with those of the initial one, in the same view. Let $\bar{\mathbf{n}}$ and $\mathbf{n}$ be the normals of the initial and the deformed depth maps, respectively. For unit normals, we get the residual
\begin{equation}
  \tfrac{1}{2}\lVert\mathbf{n}-\bar{\mathbf{n}}\rVert^2 = 1-\mathbf{n}^\top\bar{\mathbf{n}}.
\end{equation}

\subsection{The Objective Function}
The full objective is
\begin{equation}\label{eq:lm-objective}
  \begin{aligned}
  E(\boldsymbol{\Omega})
  &=
  \frac{w_{\mathrm{d}}}{2|\mathcal{C}|}
  \sum_{(i,j,\mathbf{p})\in\mathcal{C}}
  \rho_\tau\bigl(e_{ij}(\mathbf{p})\bigr)
  \\ &+
  \frac{w_{\mathrm{dt}}}{|\mathcal{C}^{\mathrm{dt}}|}
  \sum_{(i,j,\mathbf{p})\in\mathcal{C}^{\mathrm{dt}}}
  h_\delta\bigl(\min(e^{\mathrm{dt}}_{ij}(\mathbf{p}),\tau_{\mathrm{dt}})\bigr)
  \\
  &+
  \frac{\lambda_n}{2|\mathcal{N}|}
  \sum_{(i,\mathbf{p})\in\mathcal{N}}
  \lVert
    \mathbf{n}_i(\mathbf{p})-\bar{\mathbf{n}}_i(\mathbf{p})
  \rVert^2.
  \end{aligned}
\end{equation}
All experiments in \cref{sec:results:depth} use $w_{\mathrm{d}}=\lambda_n=0$.
For the depth residuals, we use squared errors made robust by truncation,
\begin{equation}
  \rho_\tau(e)=\min(e^2,\tau^2),
\end{equation}
with $\tau$ gradually decaying from $0.05$ to $0.02$ over the first half of the iterations (as in EPO).
In the Gauss--Newton model, an edge residual enters as a squared residual with the iteratively reweighted least-squares weight
\begin{equation}
  w(e) = \begin{cases} 1, & e \le \delta,\\ \delta/e, & \delta < e < \tau_{\mathrm{dt}},\\
  0, & e \ge \tau_{\mathrm{dt}}, \end{cases}
\end{equation}
where the last case is an outlier with constant cost $h_\delta(\tau_{\mathrm{dt}})$, like a truncated depth residual. Note that $w(e)$ is not the same as $w_\mathrm{dt}$.

Here, $\boldsymbol{\Omega}$ collects all unknowns, $\mathcal{C}$ and $\mathcal{C}^{\mathrm{dt}}$ contain the valid projected samples, \ie, the triples $(i,j,\mathbf{p})$ of a directed pair and a source sample (a grid pixel for the depth term, an edge pixel for the edge term) whose projection into image $j$ is valid, and $\mathcal{N}$ contains the image--pixel pairs whose five-point stencils are valid and do not cross a relative depth jump larger than $\epsilon_n = 0.15$. The weights $w_{\mathrm{d}}$, $w_{\mathrm{dt}}$, and $\lambda_n$ control the depth, edge, and normal terms, respectively.

Define the inlier sets as
\begin{equation}\label{eq:inlier-sets}
   \begin{aligned}
         \mathcal{I} &:= \bigl\{(i,j,\mathbf{p})\in\mathcal{C} : |e_{ij}(\mathbf{p})|<\tau\bigr\}, \\ \mathcal{I}^{\mathrm{dt}} &:= \bigl\{(i,j,\mathbf{p})\in\mathcal{C}^{\mathrm{dt}} :
  e^{\mathrm{dt}}_{ij}(\mathbf{p})<\tau_{\mathrm{dt}}\bigr\}.
   \end{aligned}
\end{equation}
The sets $\mathcal{C}$, $\mathcal{C}^{\mathrm{dt}}$ and $\mathcal{N}$, their normalising counts, and the cutoffs $\tau$ and $\tau_{\mathrm{dt}}$ are held fixed while computing and assessing an LM step. Each outlier contributes a constant, $w_{\mathrm{d}}\tau^2/(2|\mathcal{C}|)$ for a depth sample and $w_{\mathrm{dt}}h_\delta(\tau_{\mathrm{dt}})/|\mathcal{C}^{\mathrm{dt}}|$ for an edge sample.
Trial steps are evaluated with the full robust loss, and the inlier sets are recomputed at each linearisation.

\subsection{Jacobian Derivations}\label{suppl:jacobians}

\subsubsection{Gradient of the Interpolated Target Log-Depth}
Grid pixels sit at integer coordinates. Write the pixel-square that contains $\mathbf{q}_j$ as $\bar{q}_{j, k} = \lfloor q_{j, k} \rfloor$, with fractional offsets $\eta_k = q_{j, k} - \bar q_{j, k} \in [0,1)$ for $k = x,y$, and its four corner values as $L_{mn} = L_j(\bar q_{j, x} + m,\, \bar q_{j, y} + n)$ for $m,n \in \{0,1\}$. The bilinear interpolation in \cref{eq:lm-depth-residual} is then
\begin{equation}
\begin{aligned}
  L_j(\mathbf{q}_j)
  = &(1-\eta_x)(1-\eta_y)\,L_{00} + \eta_x(1-\eta_y)\,L_{10} \\
  &+ (1-\eta_x)\,\eta_y\,L_{01} + \eta_x\eta_y\,L_{11},
\end{aligned}
\end{equation}
and its partial derivatives are
\begin{equation}\label{eq:lm-bilinear-gradient}
\begin{aligned}
  \frac{\partial L_j}{\partial q_{j, x}}
  &= (1-\eta_y)\,(L_{10} - L_{00}) + \eta_y\,(L_{11} - L_{01}), \\
  \frac{\partial L_j}{\partial q_{j, y}}
  &= (1-\eta_x)\,(L_{01} - L_{00}) + \eta_x\,(L_{11} - L_{10}).
\end{aligned}
\end{equation}
At each LM iteration, we form the forward-difference maps $\Delta_x L_j = L_j(\cdot + \mathbf{e}_x) - L_j$ and $\Delta_y L_j = L_j(\cdot + \mathbf{e}_y) - L_j$ over the grid of image $j$, and obtain \cref{eq:lm-bilinear-gradient} by sampling them bilinearly at $(\bar q_{j, x}, q_{j, y})$ and $(q_{j, x}, \bar q_{j, y})$, respectively.  Because a valid sample requires all four corners to be valid, the differences never involve invalid pixels. We compute $\nabla\mathrm{DTF}_j$ for the edge residual in the same way.

\subsubsection{Jacobian of the Depth Residual}
Recall that
\begin{align}\label{eq:recall_eij}
  e_{ij}(\mathbf{p}) &= L_j(\mathbf{q}_j)-\log z,
  \quad \mathbf{q}_j=\pi_j(\mathbf{Y}_j),   \\
  \mathbf{Y}_j &= \mathbf{R}_{ij}\, \mathbf{X}_i(\mathbf{p}) + \mathbf{t}_{ij},
   \quad z=Y_{j, z}.  
\end{align}
Since $\mathbf{X}_i(\mathbf{p}) = \exp\big(L_i(\mathbf{p})\big)\,\mathbf{r}_i(\mathbf{p})$, increasing the source log-depth moves $\mathbf{Y}_j$ along $i$'s viewing ray through $\mathbf{p}$, expressed in the coordinate system of camera $j$,
\begin{equation}\label{eq:dy/dlogd_i}
  \mathbf{v}
  := \frac{\partial\mathbf{Y}_j}{\partial L_i(\mathbf{p})}
  = \mathbf{R}_{ij}\,\mathbf{X}_i(\mathbf{p})
  = \mathbf{Y}_j-\mathbf{t}_{ij},
\end{equation}
and with
\begin{align}
  \label{eq:dL/dtheta}
  \frac{\partial L_i(\mathbf{p})}{\partial \boldsymbol{\theta}_i} &= \boldsymbol{\phi}_i(\mathbf{p})^\top,
\end{align}
gives
\begin{equation}\label{eq:dy/dtheta_i}
  \frac{\partial\mathbf{Y}_j}{\partial\boldsymbol{\theta}_i}
  = \frac{\partial\mathbf{Y}_j}{\partial L_i(\mathbf{p})}
    \frac{\partial L_i(\mathbf{p})}{\partial\boldsymbol{\theta}_i}
  = \mathbf{v}\,\boldsymbol{\phi}_i(\mathbf{p})^\top .
\end{equation}
Moving $\mathbf{Y}_j$ changes both the sampling location $\mathbf{q}_j$ in image $j$ and the depth $z$ of $\mathbf{Y}_j$ in the coordinate system of camera $j$. For each coordinate $a\in\{x,y,z\}$, applying the chain rule to \cref{eq:recall_eij} gives
\begin{equation}
  \frac{\partial e_{ij}}{\partial Y_{j, a}}
  =
  \frac{\partial L_j}{\partial q_{j, x}}
  \frac{\partial q_{j, x}}{\partial Y_{j, a}}
  +
  \frac{\partial L_j}{\partial q_{j, y}}
  \frac{\partial q_{j, y}}{\partial Y_{j, a}}
  -
  \frac{1}{z}\frac{\partial z}{\partial Y_{j, a}},
\end{equation}
where the derivatives of the interpolated target log-depth are evaluated at $\mathbf{q}_j$. Collecting these derivatives into a row vector yields
\begin{equation}\label{eq:lm-sensitivity}
\begin{aligned}
  \boldsymbol{\psi}^\top
  :&= \frac{\partial e_{ij}}{\partial\mathbf{Y}_j}
   = \nabla L_j(\mathbf{q}_j)^\top \mathbf{J}_\pi(\mathbf{Y}_j) - \frac{\mathbf{e}_z^\top}{z},
  \\
  \mathbf{J}_\pi(\mathbf{Y}_j)
  :&= \frac{\partial\mathbf{q}_j}{\partial\mathbf{Y}_j}
   = \frac{f_j}{z}
  \begin{bmatrix}
    1 & 0 & -Y_{j, x}/z \\
    0 & 1 & -Y_{j, y}/z
  \end{bmatrix},
\end{aligned}
\end{equation}
Combining \cref{eq:dy/dtheta_i,eq:lm-sensitivity} gives
\begin{equation}\label{eq:de_ij/dtheta_i-frozen}
\begin{aligned}
  \frac{\partial e_{ij}}{\partial\boldsymbol{\theta}_i}
=
    \frac{\partial e_{ij}}{\partial\mathbf{Y}_j}
     \frac{\partial\mathbf{Y}_j}{\partial L_i(\mathbf{p})}
\frac{\partial L_i(\mathbf{p})}{\partial\boldsymbol{\theta}_i}
    =
     \underbrace{\boldsymbol{\psi}^\top \mathbf{v}}_{\kappa}\boldsymbol{\phi}_i(\mathbf{p})^\top,
\end{aligned}
\end{equation}
where $\kappa = \partial e_{ij}/\partial L_i(\mathbf{p})$ is the sensitivity of the residual to the source log-depth, and by \cref{eq:lm-sensitivity,eq:dy/dlogd_i}, it splits into
\begin{equation}\label{eq:lm-kappa}
  \kappa
  = \nabla L_j(\mathbf{q}_j)^\top
    \underbrace{\mathbf{J}_\pi(\mathbf{Y}_j)\,\mathbf{v}}_{\partial\mathbf{q}_j/\partial L_i(\mathbf{p})}
    - \frac{v_z}{z}.
\end{equation}
Since neither $\mathbf{q}_j$ nor $z$ depends on $\boldsymbol{\theta}_j$, the interpolation weights are fixed when differentiating with respect to the target parameters. Therefore, with \cref{eq:dL/dtheta}, we get
\begin{equation}\label{eq:de_ij/dtheta_j-frozen}
    \begin{aligned}
  \frac{\partial e_{ij}(\mathbf{p})}
       {\partial\boldsymbol{\theta}_j}
  &=
  \frac{\partial}{\partial\boldsymbol{\theta}_j}
  \left(
    \sum_{\mathbf{p}'} b_{\mathbf{p}'}(\mathbf{q}_j)
    L_j(\mathbf{p}')-\log z
  \right)
  \\
  &=
 \sum_{\mathbf{p}'} b_{\mathbf{p}'}(\mathbf{q}_j)
    \frac{\partial}{\partial\boldsymbol{\theta}_j}L_j(\mathbf{p}')
  \\
  &=
  \sum_{\mathbf{p}'} b_{\mathbf{p}'}(\mathbf{q}_j)
  \boldsymbol{\phi}_j(\mathbf{p}')^\top
  =
  \boldsymbol{\phi}_j(\mathbf{q}_j)^\top,
\end{aligned}
\end{equation}
where
\[
  \boldsymbol{\phi}_j(\mathbf{q}_j)
  :=
  \sum_{\mathbf{p}'} b_{\mathbf{p}'}(\mathbf{q}_j)
  \boldsymbol{\phi}_j(\mathbf{p}').
\]

\subsubsection{Jacobian of the Edge Residual}
The edge residual responds to moving $\mathbf{Y}_j$ only through the projection,
\begin{equation}\label{eq:lm-dtf-sensitivity}
  \boldsymbol{\psi}_{\mathrm{dt}}^\top = \frac{\partial e_{ij}^{\mathrm{dt}}}{\partial \mathbf{Y}_j}
  = \nabla \mathrm{DTF}_j(\mathbf{q}_j)^\top \mathbf{J}_\pi(\mathbf{Y}_j),
\end{equation}
\ie, \cref{eq:lm-sensitivity} without the $-\mathbf{e}_z^\top / z$ term and with the distance gradient in place of the log-depth gradient. $\nabla \mathrm{DTF}_j$ is the exact derivative of its bilinear interpolant (\cref{eq:lm-bilinear-gradient}). Since $\mathrm{DTF}_j$ is fixed, its forward-difference maps are precomputed once. $\mathbf{J}_\pi$ uses the focal length at the resolution of $\mathrm{DTF}_j$. As for the depth residual, the source parameters act on $e^{\mathrm{dt}}_{ij}$ only through $\mathbf{Y}_j$. With \cref{eq:dy/dlogd_i,eq:dL/dtheta},
\begin{equation}\label{eq:lm-dtf-jacobian-frozen}
  \frac{\partial e^{\mathrm{dt}}_{ij}(\mathbf{p})}{\partial \boldsymbol{\theta}_i}
  =
  \frac{\partial e^{\mathrm{dt}}_{ij}}{\partial \mathbf{Y}_j}
  \frac{\partial \mathbf{Y}_j}{\partial L_i(\mathbf{p})}
  \frac{\partial L_i(\mathbf{p})}{\partial \boldsymbol{\theta}_i}
  =
  \underbrace{\boldsymbol{\psi}_{\mathrm{dt}}^\top \mathbf{v}}_{\kappa_{\mathrm{dt}}}\,
  \boldsymbol{\phi}_i(\mathbf{p})^\top,
\end{equation}
where $\kappa_{\mathrm{dt}} = \partial e^{\mathrm{dt}}_{ij}/\partial L_i(\mathbf{p}) = \nabla\mathrm{DTF}_j(\mathbf{q}_j)^\top \mathbf{J}_\pi(\mathbf{Y}_j)\,\mathbf{v}$ is the change of the edge distance when the source log-depth increases. Unlike $L_j$, the distance field $\mathrm{DTF}_j$ does not depend on any unknowns (the edges of image $j$ do not move when its depth changes), and neither do $\mathbf{q}_j$ or $\mathbf{Y}_j$ depend on $\boldsymbol{\theta}_j$, so
\begin{equation}\label{eq:dtf:de_ij/dtheta_j}
  \frac{\partial e^{\mathrm{dt}}_{ij}(\mathbf{p})}{\partial \boldsymbol{\theta}_j}
  = \mathbf{0}^\top.
\end{equation}

\subsubsection{Jacobian of the Normal Residual}\label{suppl:normal-term-ls}
We start by deriving the normals. Using unnormalized central-difference tangents, we compute
\begin{align}\label{eq:sx}
  \mathbf{s}_x
  &= \mathbf{X}_i(\mathbf{p}+\mathbf{e}_x)
     -\mathbf{X}_i(\mathbf{p}-\mathbf{e}_x),
  \\ \label{eq:sy}
  \mathbf{s}_y
  &= \mathbf{X}_i(\mathbf{p}+\mathbf{e}_y)
     -\mathbf{X}_i(\mathbf{p}-\mathbf{e}_y),
  \\
  \mathbf{m}
  &= \mathbf{s}_x\times\mathbf{s}_y,
  \qquad
  \mathbf{n}_i(\mathbf{p})
  = \frac{\mathbf{m}}{\lVert\mathbf{m}\rVert},
\end{align}
where $\mathbf{e}_x, \mathbf{e}_y$ are the unit steps between neighbouring grid pixels. We require $\lVert\mathbf{m}\rVert>0$ for the normal and its derivative to be defined. Below, write
$\mathbf{n}=\mathbf{n}_i(\mathbf{p})$ and introduce the shorthand
\begin{equation}
  \mathbf{X}_{\alpha\pm}
  = \mathbf{X}_i(\mathbf{p}\pm\mathbf{e}_\alpha),
  \quad
  \boldsymbol{\phi}_{\alpha\pm}
  = \boldsymbol{\phi}_i(\mathbf{p}\pm\mathbf{e}_\alpha),
\end{equation}
for $\alpha\in\{x,y\}$. Let $\theta_{i,\ell}$ denote the $\ell$-th scalar component of $\boldsymbol{\theta}_i\in\mathbb{R}^{r_i+1}$, and let $\phi_{i,\ell}(\mathbf{p}')$ denote the corresponding component of $\boldsymbol{\phi}_i(\mathbf{p}')$. We get
\begin{equation}
  \frac{\partial\mathbf{X}_i(\mathbf{p}')}{\partial\theta_{i,\ell}}
  =
  \mathbf{X}_i(\mathbf{p}')\phi_{i,\ell}(\mathbf{p}'),
\end{equation}
because $\mathbf{X}_i=d_i\mathbf{r}_i$ and
$\partial d_i/\partial\theta_{i,\ell}=d_i\phi_{i,\ell}$.
Consequently,
\begin{equation}
  \frac{\partial\mathbf{s}_\alpha}{\partial\theta_{i,\ell}}
  =
  \mathbf{X}_{\alpha+}\phi_{\alpha+,\ell}
  -\mathbf{X}_{\alpha-}\phi_{\alpha-,\ell},
  \qquad \alpha\in\{x,y\}.
\end{equation}
The cross-product rule yields
\begin{align}
  \frac{\partial\mathbf{m}}{\partial\theta_{i,\ell}}
  &=
  \frac{\partial\mathbf{s}_x}{\partial\theta_{i,\ell}}
  \times\mathbf{s}_y
  +
  \mathbf{s}_x\times
  \frac{\partial\mathbf{s}_y}{\partial\theta_{i,\ell}}
  \\
  &=
  [\mathbf{s}_x]_\times
  \frac{\partial\mathbf{s}_y}{\partial\theta_{i,\ell}}
  -
  [\mathbf{s}_y]_\times
  \frac{\partial\mathbf{s}_x}{\partial\theta_{i,\ell}},
\end{align}
where $[\mathbf{a}]_\times\mathbf{b}
=\mathbf{a}\times\mathbf{b}$.
Writing $m_k$ for the $k$-th scalar component of $\mathbf{m}$, the derivative of its norm is
\begin{align}
  \frac{\partial\lVert\mathbf{m}\rVert}{\partial\theta_{i,\ell}}
  &=
  \frac{1}{\lVert\mathbf{m}\rVert}
  \sum_{k=1}^3
  m_k\frac{\partial m_k}{\partial\theta_{i,\ell}}
  \\
  &=
  \frac{\mathbf{m}^\top}{\lVert\mathbf{m}\rVert}
  \frac{\partial\mathbf{m}}{\partial\theta_{i,\ell}}.
\end{align}
Applying the quotient rule to
$\mathbf{n}=\mathbf{m}/\lVert\mathbf{m}\rVert$ therefore gives
\begin{align}
  \frac{\partial\mathbf{n}}{\partial\theta_{i,\ell}}
   &=
   \frac{\lVert \mathbf{m} \rVert\frac{\partial \mathbf{m}}{\partial \theta_{i,\ell}}-\mathbf{m}\frac{\partial \lVert \mathbf{m} \rVert}{\partial \theta_{i,\ell}}}
  {\lVert \mathbf{m} \rVert^2}
  \\ &=
  \frac{1}{\lVert\mathbf{m}\rVert}
  \frac{\partial\mathbf{m}}{\partial\theta_{i,\ell}}
  -
  \frac{\mathbf{m}}{\lVert\mathbf{m}\rVert^2}
  \frac{\partial\lVert\mathbf{m}\rVert}{\partial\theta_{i,\ell}}
  \\
  &=
  \frac{1}{\lVert\mathbf{m}\rVert}
  \left(
    \mathbf{I}
    -\frac{\mathbf{m}\mathbf{m}^\top}{\lVert\mathbf{m}\rVert^2}
  \right)
  \frac{\partial\mathbf{m}}{\partial\theta_{i,\ell}}
  \\
  &=
  \frac{\mathbf{I}-\mathbf{n}\mathbf{n}^\top}
       {\lVert\mathbf{m}\rVert}
  \frac{\partial\mathbf{m}}{\partial\theta_{i,\ell}}.
\end{align}
Collecting these derivatives as columns for $\ell=1,\dots,r_i+1$ yields the Jacobian
\begin{equation}\label{eq:jacobian-normal}
\mathbf{J}_n = 
  \frac{\partial\mathbf{n}}{\partial\boldsymbol{\theta}_i}
  =
  \frac{\mathbf{I}-\mathbf{n}\mathbf{n}^\top}
       {\lVert\mathbf{m}\rVert}
  \left(
    [\mathbf{s}_x]_\times
    \frac{\partial\mathbf{s}_y}{\partial\boldsymbol{\theta}_i}
    -
    [\mathbf{s}_y]_\times
    \frac{\partial\mathbf{s}_x}{\partial\boldsymbol{\theta}_i}
  \right),
\end{equation}
with $\mathbf{J}_n\in\mathbb{R}^{3\times(r_i+1)}$, where
\begin{equation}
  \frac{\partial\mathbf{s}_\alpha}
       {\partial\boldsymbol{\theta}_i}
  =
  \mathbf{X}_{\alpha+}\boldsymbol{\phi}_{\alpha+}^\top
  -\mathbf{X}_{\alpha-}\boldsymbol{\phi}_{\alpha-}^\top,
  \qquad \alpha\in\{x,y\}.
\end{equation}
Since the reference normals are fixed, this is also the Jacobian
of the normal residual $\mathbf{n}_i-\bar{\mathbf{n}}_i$.

A uniform log-depth offset $\Delta c_i$ scales every back-projected point by the same positive factor. This scales $\mathbf{m}$ but leaves $\mathbf{n}$ unchanged, so $\partial\mathbf{n}/\partial\Delta c_i=\mathbf{0}$. With fixed intrinsics, the normal residuals therefore constrain only $\boldsymbol{\beta}_i$ and contribute only to the diagonal image blocks of the normal equations. If focal lengths are also optimized, the normal residuals additionally depend on them through the back-projection rays (see \cref{eq:normal-focal}). They remain independent of camera poses because the normals are compared in the camera's own frame.

\subsubsection{Pose Jacobians}
To project the backprojected source point into view $j$, we first
transform it from camera $i$ to world coordinates, then from world
coordinates to camera $j$. Since both poses are world-to-camera
transforms, the two steps give
\begin{equation}
    \mathbf{Y}_j
    = \mathbf{T}_j \mathbf{T}_i^{-1} \mathbf{X}_i(\mathbf{p}).
\end{equation}
We hold the source pixel and its depth fixed and differentiate this
mapping with respect to each pose separately. A source pose perturbation
changes the camera-to-world step, while a target pose perturbation
changes the world-to-camera step.

Perturbing the source pose moves the world point
$\mathbf{X} = \mathbf{T}_i^{-1} \mathbf{X}_i(\mathbf{p})$ to
\begin{equation}
    (\operatorname{Exp}(\boldsymbol{\xi}_i)\mathbf{T}_i)^{-1}\mathbf{X}_i(\mathbf{p})=\mathbf{T}_i^{-1}\operatorname{Exp}(-\boldsymbol{\xi}_i)\mathbf{X}_i(\mathbf{p}),
\end{equation}
and perturbing the target pose moves $\mathbf{Y}_j=\mathbf{T}_j\mathbf{X}$ to $\operatorname{Exp}(\boldsymbol{\xi}_j)\mathbf{T}_j\mathbf{X}=\operatorname{Exp}(\boldsymbol{\xi}_j)\mathbf{Y}_j$. So from \cref{eq:first-order-se3}, we get
\begin{equation}
    \operatorname{Exp}(\boldsymbol{\xi}_j)\mathbf{Y}_j \approx  \mathbf{Y}_j + \boldsymbol{\omega}_j\times\mathbf{Y}_j + \boldsymbol{\chi}_j.
\end{equation}
Using $\boldsymbol{\omega}\times\mathbf{X} = -[\mathbf{X}]_\times\boldsymbol{\omega}$, this becomes
\begin{equation}
  \operatorname{Exp}(\boldsymbol{\xi}_j)\,\mathbf{Y}_j
  \approx 
  \mathbf{Y}_j + \begin{bmatrix} \mathbf{I} & -[\mathbf{Y}_j]_\times \end{bmatrix}\boldsymbol{\xi}_j .
\end{equation}
For the source pose, we again obtain from \cref{eq:first-order-se3}
\begin{equation}
  \begin{aligned}
  \operatorname{Exp}(-\boldsymbol{\xi}_i)\,\mathbf{X}_i(\mathbf{p})
  &\approx
  \mathbf{X}_i(\mathbf{p}) - \boldsymbol{\chi}_i + [\mathbf{X}_i(\mathbf{p})]_\times\boldsymbol{\omega}_i
  \\&=
  \mathbf{X}_i(\mathbf{p}) - \begin{bmatrix} \mathbf{I} & -[\mathbf{X}_i(\mathbf{p})]_\times \end{bmatrix}\boldsymbol{\xi}_i ,
  \end{aligned}
\end{equation}
so that
 $\mathbf{Y}_j \approx \mathbf{R}_{ij}\mathbf{X}_i(\mathbf{p}) + \mathbf{t}_{ij}
 - \mathbf{R}_{ij}\begin{bmatrix} \mathbf{I} & -[\mathbf{X}_i(\mathbf{p})]_\times \end{bmatrix}\boldsymbol{\xi}_i$, since $\mathbf{Y}_j = \mathbf{R}_{ij}\operatorname{Exp}(-\boldsymbol{\xi}_i)\,\mathbf{X}_i(\mathbf{p}) + \mathbf{t}_{ij}$.
Hence
\begin{equation}
\begin{aligned}
  \frac{\partial \mathbf{Y}_j}{\partial \boldsymbol{\xi}_i}
  &= -\mathbf{R}_{ij} \begin{bmatrix} \mathbf{I} & -[\mathbf{X}_i(\mathbf{p})]_\times \end{bmatrix},
  \\
  \frac{\partial \mathbf{Y}_j}{\partial \boldsymbol{\xi}_j}
  &= \begin{bmatrix} \mathbf{I} & -[\mathbf{Y}_j]_\times \end{bmatrix}.
\end{aligned}
\end{equation}
Any residual $e$ of a projected sample depends on the poses only through $\mathbf{Y}_j$, so
\begin{equation}\label{eq:pose-jacobian}
  \frac{\partial e}{\partial \boldsymbol{\xi}_i} = \frac{\partial e}{\partial \mathbf{Y}_j}\,\frac{\partial \mathbf{Y}_j}{\partial \boldsymbol{\xi}_i},
  \qquad
  \frac{\partial e}{\partial \boldsymbol{\xi}_j} = \frac{\partial e}{\partial \mathbf{Y}_j}\,\frac{\partial \mathbf{Y}_j}{\partial \boldsymbol{\xi}_j},
\end{equation}
with $\partial e/\partial\mathbf{Y}_j = \boldsymbol{\psi}^\top$ (\cref{eq:lm-sensitivity}) for the depth residual and $\boldsymbol{\psi}_{\mathrm{dt}}^\top$ (\cref{eq:lm-dtf-sensitivity}) for the edge residual. The normal residuals do not depend on the poses, since normals are compared in each camera's own frame. The $\boldsymbol{\theta}$ Jacobians are unchanged from \cref{eq:de_ij/dtheta_i-frozen,eq:de_ij/dtheta_j-frozen,eq:lm-dtf-jacobian-frozen}.

\subsubsection{Focal-Length Jacobians}
With $f_i = e^{\gamma_i}$ and principal point $\mathbf{o}_i$, the ray of pixel
$\mathbf{p} = (p_x, p_y)$ is
\begin{equation}
  \mathbf{r}_i(\mathbf{p}) = \mathbf{K}_i^{-1}\tilde{\mathbf{p}}
  = \begin{bmatrix} (p_x - o_{i,x})/f_i \\ (p_y - o_{i,y})/f_i \\ 1 \end{bmatrix}.
\end{equation}
So
\begin{equation}
  \frac{\partial \mathbf{r}_i}{\partial \gamma_i}
  = -\begin{bmatrix} (p_x - o_{i,x})/f_i \\ (p_y - o_{i,y})/f_i \\ 0 \end{bmatrix}
  = -\big(\mathbf{r}_i(\mathbf{p}) - \mathbf{e}_z\big).
\end{equation}
With $\mathbf{Y}_j = \mathbf{R}_{ij}\, \mathbf{X}_i(\mathbf{p}) + \mathbf{t}_{ij}$ (see \cref{eq:y}) and $\mathbf{X}_i(\mathbf{p}) = d_i(\mathbf{p})\,\mathbf{r}_i(\mathbf{p})$, where $d_i(\mathbf{p})$ does not depend on $\gamma_i$, we get
\begin{equation}
    \frac{\partial\mathbf{Y}_j}{\partial\gamma_i}
    = \mathbf{R}_{ij}\, d_i(\mathbf{p})\,\frac{\partial \mathbf{r}_i}{\partial \gamma_i}
    = -\,d_i(\mathbf{p})\,\mathbf{R}_{ij}\big(\mathbf{r}_i(\mathbf{p}) - \mathbf{e}_z\big),
\end{equation}
and hence, for any projected residual $e$,
\begin{equation}
    \frac{\partial e}{\partial\gamma_i}
    = \frac{\partial e}{\partial\mathbf{Y}_j}\,\frac{\partial\mathbf{Y}_j}{\partial\gamma_i}
    = -\,d_i(\mathbf{p})\,\frac{\partial e}{\partial\mathbf{Y}_j}\,\mathbf{R}_{ij}\big(\mathbf{r}_i(\mathbf{p}) - \mathbf{e}_z\big),
\end{equation}
with $\partial e/\partial\mathbf{Y}_j = \boldsymbol{\psi}^\top$ or $\boldsymbol{\psi}_{\mathrm{dt}}^\top$. The target focal length enters only the projection $\mathbf{q}_j = f_j(Y_{j, x}/z, Y_{j, y}/z)^\top + \mathbf{o}_j$. Neither $\mathbf{Y}_j$ nor $z$ depends on it. Since $\partial f_j/\partial\gamma_j = f_j$,
\begin{equation}
\begin{aligned}
    \frac{\partial\mathbf{q}_j}{\partial\gamma_j}
    &= f_j \begin{bmatrix} Y_{j, x}/z \\ Y_{j, y}/z \end{bmatrix}
    = \mathbf{q}_j - \mathbf{o}_j,
    \\
    \frac{\partial e}{\partial\gamma_j}
    &= \frac{\partial e}{\partial\mathbf{q}_j}\frac{\partial\mathbf{q}_j}{\partial\gamma_j}=\frac{\partial e}{\partial\mathbf{q}_j}(\mathbf{q}_j - \mathbf{o}_j),
\end{aligned}
\end{equation}
with $\partial e/\partial\mathbf{q}_j = \nabla L_j(\mathbf{q}_j)^\top$ for the depth residual (\cref{eq:lm-depth-residual}) and $\nabla\mathrm{DTF}_j(\mathbf{q}_j)^\top$ for the edge residual (\cref{eq:lm-dtf-sensitivity}). For a camera shared by all images, $\gamma_i = \gamma_j = \gamma$ and the two contributions add.

The normal residuals of image $i$ also depend on $\gamma_i$, through the rays in $\mathbf{X}_i$: changing the focal length stretches or flattens the back-projected surface.
Since $\partial\mathbf{X}_i(\mathbf{p}')/\partial\gamma_i
 = -d_i(\mathbf{p}')\big(\mathbf{r}_i(\mathbf{p}') - \mathbf{e}_z\big)$, the derivative $\partial\mathbf{n}/\partial\gamma_i$ follows from
\cref{eq:jacobian-normal} by replacing $\partial\mathbf{s}_\alpha/\partial\boldsymbol{\theta}_i$ with
\begin{equation}\label{eq:normal-focal}
\begin{aligned}
  \frac{\partial\mathbf{s}_\alpha}{\partial\gamma_i}
  = &\frac{\partial\mathbf{X}_i(\mathbf{p}+\mathbf{e}_\alpha)}{\partial\gamma_i}
   - \frac{\partial\mathbf{X}_i(\mathbf{p}-\mathbf{e}_\alpha)}{\partial\gamma_i}
  \\
  = &-d_i(\mathbf{p}+\mathbf{e}_\alpha)\big(\mathbf{r}_i(\mathbf{p}+\mathbf{e}_\alpha)-\mathbf{e}_z\big)
     \\
    &+ d_i(\mathbf{p}-\mathbf{e}_\alpha)\big(\mathbf{r}_i(\mathbf{p}-\mathbf{e}_\alpha)-\mathbf{e}_z\big),
\end{aligned}
\end{equation}
for $\alpha\in\{x,y\}$ since $\mathbf{s}_\alpha = \mathbf{X}_i(\mathbf{p}+\mathbf{e}_\alpha) - \mathbf{X}_i(\mathbf{p}-\mathbf{e}_\alpha)$ (see \cref{eq:sx,eq:sy}).

\subsection{Normal Equations}
Let $e_k$, $k=1,\dots,M$, enumerate all unweighted scalar residuals used in the current linearisation, across all images and all view-graph pairs. Their weights $w_k$, read off \cref{eq:lm-objective}, are
\[
\begin{array}{c|c}
  \text{Scalar residual }e_k & \text{Weight }w_k \\ \hline
  e_{ij}(\mathbf{p}),\quad (i,j,\mathbf{p})\in\mathcal{I}
    & w_{\mathrm{d}}/|\mathcal{C}| \\
  e^{\mathrm{dt}}_{ij}(\mathbf{p}),\quad (i,j,\mathbf{p})\in\mathcal{I}^{\mathrm{dt}}
    & w_{\mathrm{dt}}\,w\bigl(e^{\mathrm{dt}}_{ij}(\mathbf{p})\bigr)/|\mathcal{C}^{\mathrm{dt}}| \\
  n_{i,a}(\mathbf{p})-\bar n_{i,a}(\mathbf{p}),
  \quad (i,\mathbf{p})\in\mathcal{N}
    & \lambda_n/|\mathcal{N}|
\end{array}
\]
The edge weights include the IRLS weight $w(e)$ of the current residual, so like the inlier sets they are recomputed at each linearisation (LM iteration). Each normal residual contributes three scalar entries ($a=x,y,z$).

Define the unweighted residual vector, its derivative
matrix, and the diagonal weight matrix by
\begin{align}
  \mathbf{e}&=(e_1,\dots,e_M)^\top,
  \quad
  \mathbf{J}_{k,:}
  =\frac{\partial e_k}{\partial\boldsymbol{\Omega}}\in\mathbb{R}^{1\times R},
  \\
  \mathbf{W}&=\operatorname{diag}(w_1,\dots,w_M),
\end{align}
with $R=\sum_i(r_i+8)$ before removing the gauge unknowns. Locally, while the inlier sets and IRLS weights are held fixed, the Gauss--Newton model of the objective is
\[
  E \approx \frac12\mathbf{e}^\top\mathbf{W}\mathbf{e} + \text{const},
\]
where the constant collects the truncated depth and edge outliers. The model is exact for the depth and normal terms and matches the gradient of the Huber edge terms. The gradient and Gauss--Newton Hessian approximation are
\begin{equation}
  \mathbf{g}=\mathbf{J}^\top\mathbf{W}\mathbf{e},
  \quad
  \mathbf{H}=\mathbf{J}^\top\mathbf{W}\mathbf{J},
\end{equation}
with $\mathbf{J}\in\mathbb{R}^{M\times R}, \mathbf{W}\in\mathbb{R}^{M\times M},
  \mathbf{e}\in\mathbb{R}^{M\times 1}$.

\subsubsection{The Components of the Normal Equation}
With $\boldsymbol{\Omega}_i = [\boldsymbol{\theta}_i;\boldsymbol{\xi}_i;\gamma_i]\in\mathbb{R}^{r_i+8}$ and the per-residual rows $\mathbf{J}_{\mathrm{src}} = \partial e/\partial\boldsymbol{\Omega}_i$ and $\mathbf{J}_{\mathrm{tgt}} = \partial e/\partial\boldsymbol{\Omega}_j$, each residual with weight $w$ contributes
\begin{align}
    \mathbf{H}_{ii} &\mathrel{+}= w\,\mathbf{J}_{\mathrm{src}}^\top\mathbf{J}_{\mathrm{src}}, &
    \mathbf{g}_i &\mathrel{+}= w\,\mathbf{J}_{\mathrm{src}}^\top e, \\
    \mathbf{H}_{jj} &\mathrel{+}= w\,\mathbf{J}_{\mathrm{tgt}}^\top\mathbf{J}_{\mathrm{tgt}}, &
    \mathbf{g}_j &\mathrel{+}= w\,\mathbf{J}_{\mathrm{tgt}}^\top e, \\
    \mathbf{H}_{ij} &\mathrel{+}= w\,\mathbf{J}_{\mathrm{src}}^\top\mathbf{J}_{\mathrm{tgt}}, &
    \mathbf{H}&_{ji} = \mathbf{H}_{ij}^\top.
\end{align}
For an edge residual, the $\boldsymbol{\theta}_j$ entries of $\mathbf{J}_{\mathrm{tgt}}$ are zero. Normal residuals involve a single image and contribute only to $\mathbf{H}_{ii}$ and $\mathbf{g}_i$ (and to the row of $\gamma$). For a camera shared by all images, $\gamma$ is removed from the blocks ($\boldsymbol{\Omega}_i\in\mathbb{R}^{r_i+7}$) and becomes one global unknown, whose row and column couple to every image. The reference camera's $\boldsymbol{\xi}$ is removed before solving and, when the depth
parameters are free, the global scale is fixed as well (see \cref{suppl:gauge}).

\subsubsection{Additional Details on the LM Step}
Each iteration solves
\begin{equation}\label{eq:lm-step}
  (\mathbf{H} + \mu\, \mathbf{D})\, \boldsymbol{\delta} = -\mathbf{g},
  \qquad \mathbf{D} = \operatorname{diag}(\mathbf{H}),
\end{equation}
which makes the damping invariant to the different units of the unknowns. The step is judged by the gain ratio
\begin{equation}
  \varrho = \frac{E(\boldsymbol{\Omega}) - E(\boldsymbol{\Omega} + \boldsymbol{\delta})}
                 {\tfrac{1}{2}\, \boldsymbol{\delta}^\top (\mu \mathbf{D} \boldsymbol{\delta} - \mathbf{g})},
\end{equation}
whose denominator is the decrease predicted by the Gauss--Newton model. If $\varrho > 0$, the step is accepted and $\mu \leftarrow \max\big(\mu \max(\tfrac{1}{3}, 1 - (2\varrho - 1)^3), 10^{-6}\big)$, $\nu \leftarrow 2$; otherwise it is rejected and $\mu \leftarrow \mu\nu$, $\nu \leftarrow 2\nu$. We start from $\mu = 10^{-3}$, and a failed iteration restarts the damping. All view-graph pairs are used in every iteration, and the sample sets, cutoffs, and IRLS weights are updated at every iteration.

We run 50 iterations. During the first 25, $\tau_{\mathrm{dt}}$ decreases from 10 to 1.5\,px and only the cameras are refined. In the remaining ones, cameras and depths are refined jointly. Once $\tau_{\mathrm{dt}}$ is final and the depths are free, we stop early when no step is accepted, or the accepted step is below $10^{-5}$ in every unknown, with rotations in radians, log focal lengths and depth coefficients as they are, and translations divided by the median edge depth.

\subsection{Gauge Freedom}\label{suppl:gauge}
With free poses, every residual is invariant to a rigid motion of all cameras, which leaves all relative poses unchanged. When the depths are refined as well, scaling all depths and translations by $s$, i.e.\ $\Delta c_i \leftarrow \Delta c_i + \log s$ and $\mathbf{t}_i \leftarrow s\,\mathbf{t}_i$, also leaves every residual unchanged: depth residuals are log-ratios, edge residuals are pixel distances of unchanged projections, and normals are scale-free. We fix the gauge by removing the reference camera's $\boldsymbol{\xi}_{\mathrm{ref}}$ from the unknowns and, when the depths are refined, also its $\Delta c_{\mathrm{ref}}$, which keeps the reference image's depth scale at its initial value. Without a gauge, $\mathbf{H}$ is singular along these directions, and damping alone would let the solution drift.

\subsection{Depth and Normal Residuals in Experiments}
\Cref{tab:suppl_terms} presents an ablation where we try out the normal and depth terms. Adding depth consistency raises F1 at 5 cm from 58.8\% to 59.5\%, while increasing runtime from 2.5 to 4.2 s. The edge-only variant has the highest pose AUC, and both variants without edge residuals score below VGGT-$\Omega$.

\begin{table}[t]
\centering
\caption{\textbf{Additional residuals on ETH3D} in EPO.
We add the normal ($\lambda_n=1$) and depth-consistency ($w_\mathrm{d}=100$, $\tau$ decaying from $0.05$ to $0.02$) terms of \cref{eq:lm-objective} to the edge term, and also use them without it ($w_\mathrm{dt}=0$, with depths free from the start).
The terms are used by both optimizers (\ours~selects Adam on facade).
Times are means over scenes (median of three runs), on an NVIDIA A100 40\,GB.}
\label{tab:suppl_terms}
\small
\setlength{\tabcolsep}{2pt}
\begin{tabular}{@{}l *{6}{c}@{}}
\toprule
& \textbf{Pose} & \multicolumn{4}{c}{\textbf{Depth F1} (\%)} & \\
\cmidrule(lr){2-2} \cmidrule(lr){3-6}
\textbf{Variant}
& 5$^\circ$ & 2\,cm & 5\,cm & 10\,cm & 20\,cm & \textbf{Time} (s) \\
\midrule
VGGT-$\Omega$
& 66.3 & 24.0 & 53.4 & 72.8 & 84.6 & -- \\
\ours
& 79.3 & 26.1 & 58.8 & 76.4 & 86.4 & 2.5 \\
\midrule
\multicolumn{7}{@{}l}{\textit{With the edge term}} \\
\addlinespace[2pt]
+ normals
& 78.9 & 26.4 & 58.8 & 76.4 & 86.4 & 3.4 \\
+ depth
& 78.7 & 26.9 & 59.5 & 76.6 & 86.2 & 4.2 \\
+ normals + depth
& 78.3 & 26.5 & 59.1 & 76.6 & 86.1 & 5.0 \\
\midrule
\multicolumn{7}{@{}l}{\textit{Without the edge term}} \\
\addlinespace[2pt]
depth
& 57.8 & 17.4 & 45.5 & 65.8 & 78.9 & 2.1 \\
normals + depth
& 61.6 & 19.5 & 47.5 & 67.3 & 80.6 & 2.8 \\
\bottomrule
\end{tabular}
\end{table}

\section{Full Experimental Results}\label{sec:full_experiments_results}

For brevity in the main paper, we reported only the most meaningful results. Here we report the full suite of experiments for completeness.

\subsection{Alignment of Depth from Single-view}
\begin{table*}[t]
\centering
\caption{\textbf{Bundle adjustment with single-view depth.}
All methods use BLASt3R tracks.
For depth refinement, coefficient counts denote the number of
optimized depth basis coefficients, in addition to affine log-depth
parameters. Zero coefficients denote affine log-depth optimization
only. All coefficients denote optimization over all depth basis directions.
The $\rho=0.95$ setting selects the number of basis coefficients
adaptively per image (see \cref{sec:low-rank-feat-basis}). Time is the mean reconstruction time per scene in
seconds on one A100 80\,GB.}
\label{tab:blast3r-full-experiments}
\small
\setlength{\tabcolsep}{2pt}
\resizebox{\textwidth}{!}{%
\begin{tabular}{@{}l *{6}{c} @{\hspace{10pt}} *{6}{c} @{\hspace{10pt}} *{6}{c}@{}}
\toprule
& \multicolumn{6}{c}{\textbf{ETH3D}}
& \multicolumn{6}{c}{\textbf{ScanNet++}}
& \multicolumn{6}{c}{\textbf{AerialMegaDepth}} \\
\cmidrule(lr){2-7} \cmidrule(lr){8-13} \cmidrule(lr){14-19}
& \textbf{Pose} & \multicolumn{4}{c}{\textbf{Depth F1} (\%)} &
& \textbf{Pose} & \multicolumn{4}{c}{\textbf{Depth F1} (\%)} &
& \textbf{Pose} & \multicolumn{4}{c}{\textbf{Depth F1} (\%)} & \\
\cmidrule(lr){2-2}  \cmidrule(lr){3-6}
\cmidrule(lr){8-8}  \cmidrule(lr){9-12}
\cmidrule(lr){14-14}  \cmidrule(lr){15-18}
\textbf{BA / depth coefficients}
& 1$^\circ$ & 1\,cm & 2\,cm & 5\,cm & 20\,cm & \textbf{Time}
& 1$^\circ$ & 1\,cm & 2\,cm & 5\,cm & 20\,cm & \textbf{Time}
& 1$^\circ$ & 0.5\,m & 1\,m & 2\,m & 5\,m & \textbf{Time} \\
\midrule
\multicolumn{19}{@{}l}{\textit{BLASt3R depths}} \\
\addlinespace[2pt]
No BA & 0.2 & 3.7 & 7.9 & 18.2 & 46.3 & 52.1 & 1.7 & 12.0 & 27.6 & 56.8 & 93.4 & 317.6 & 0.5 & 18.3 & 33.4 & 50.2 & 71.0 & 297.8 \\
2D BA & \best{84.7} & 4.4 & 9.3 & 20.7 & 46.5 & 62.4 & 91.6 & 3.9 & 9.7 & 25.7 & 70.2 & 338.0 & 85.1 & 12.6 & 24.7 & 40.5 & 64.4 & 314.2 \\
3D BA (fixed depth) & 84.2 & 7.0 & 14.8 & 31.0 & 62.9 & 60.9 & 91.6 & 23.7 & 47.8 & 76.7 & 96.6 & 334.5 & 85.2 & 13.0 & 25.6 & 41.7 & 65.3 & 315.6 \\
3D BA (0 coeffs.) & 84.2 & 20.7 & 39.3 & 66.1 & 89.8 & 60.6 & 91.6 & 42.9 & 72.6 & \better{92.7} & \better{99.3} & 334.3 & 85.1 & 24.6 & 40.5 & 56.7 & 77.5 & 319.6 \\
3D BA (15 coeffs.) & 83.9 & \best{26.5} & \best{47.2} & \best{72.3} & \best{92.0} & 69.0 & 91.0 & \best{48.5} & \best{77.7} & \best{95.1} & \best{99.5} & 376.1 & 85.2 & \best{31.4} & \better{48.5} & \better{64.2} & 82.6 & 323.8 \\
\midrule
\multicolumn{19}{@{}l}{\textit{\ours~(ours), VGGT-$\Omega$ depths}} \\
\addlinespace[2pt]
3D BA (0 coeffs.) & 84.2 & 19.5 & 37.1 & 64.1 & 88.8 & \best{42.2} & 91.6 & 33.8 & 60.9 & 86.0 & 98.8 & \best{265.3} & 85.5 & 22.9 & 40.0 & 58.3 & 80.6 & \best{228.6} \\
3D BA (1 coeffs.) & 84.3 & 20.2 & 37.8 & 63.8 & 88.1 & \better{48.2} & 91.6 & 34.3 & 61.4 & 86.3 & 98.8 & 314.4 & 85.3 & 23.6 & 40.9 & 59.2 & 81.3 & 240.6 \\
3D BA (4 coeffs.) & 84.4 & 20.8 & 38.5 & 64.4 & 88.1 & 49.8 & \best{91.6} & 35.1 & 62.5 & 86.9 & 98.8 & 315.0 & \better{85.6} & 24.0 & 41.6 & 60.1 & 81.9 & 244.6 \\
3D BA (8 coeffs.) & 84.4 & 21.3 & 39.1 & 65.1 & 88.5 & 48.8 & 91.6 & 36.2 & 64.0 & 87.9 & 98.9 & 317.9 & 85.5 & 24.6 & 42.5 & 60.8 & 82.3 & 245.9 \\
3D BA (adaptive, $\rho=0.95$) & 84.2 & 21.3 & 39.1 & 65.0 & 88.6 & 49.5 & 91.6 & 36.3 & 64.1 & 87.8 & 98.8 & \better{311.3} & 85.2 & 25.5 & 43.7 & 61.9 & 82.8 & \better{237.9} \\
3D BA (15 coeffs.) & 84.3 & 21.6 & 39.8 & 65.9 & 89.1 & 48.9 & 91.6 & 37.3 & 65.5 & 88.8 & 99.0 & 315.5 & \best{85.6} & 25.9 & 43.9 & 62.1 & 83.2 & 242.5 \\
3D BA (32 coeffs.) & 84.4 & 22.5 & 41.0 & 67.1 & 90.0 & 63.6 & 91.6 & 39.5 & 68.0 & 90.0 & 99.0 & 434.5 & 85.4 & 27.9 & 46.2 & 64.2 & \better{84.4} & 304.4 \\
3D BA (all coeffs.) & \better{84.5} & \better{24.4} & \better{43.8} & \better{69.8} & \better{91.8} & 131.4 & \better{91.6} & \better{44.5} & \better{73.5} & 92.5 & 99.2 & 997.3 & 85.4 & \better{30.9} & \best{49.5} & \best{67.1} & \best{86.6} & 581.7 \\
\bottomrule
\end{tabular}%
 }
\end{table*}
In \cref{sec:results:blast3r}, we replaced BLASt3R's~\cite{leroy2026blast3r} learned depth basis with ours. To complement this comparison, we evaluate different numbers of basis components for both \ours~and BLASt3R (see \cref{tab:blast3r-full-experiments}). The results show that adding basis coefficients generally improves depth F1 for both methods. On AerialMegaDepth, \ours~leads at 5 m with 15 coefficients and at 1, 2, and 5 m with all coefficients, but at a higher runtime. However, \ours~is worse than BLASt3R on ETH3D~\cite{eth3d:2017} and ScanNet++~\cite{yeshwanth2023scannet++}. Nonetheless, even though we did not train \ours~together with the rest of the components in BLASt3R nor tune a single hyperparameter, \ours~still works well inside BLASt3R. Furthermore, our method facilitates plugging in a future improved monodepth estimator in the BLASt3R pipeline, as no re-training is necessary.

\subsection{Incremental SfM}\label{suppl:sfm}
In \cref{tab:sfm-supp}, we present additional results for \ours~integrated into MP-SfM~\cite{pataki2025mp}. \ours~is very strong for tight thresholds, especially in high-overlap settings. Despite having 0.001\% as many depth parameters as the dense parameterization, \ours~is as effective a parametrization. At $1^\circ$, both \ours~and dense parametrization beat scale-only parametrization by a large margin, with \ours~as the clear winner. However, the dense parametrization seems to be better for robust pose accuracy (\ie, at a $20^\circ$ threshold). 
Note that the full MP-SfM pipeline contains a lot of hyperparameters which we did not re-tune.

\begin{table*}[t]
\centering
\caption{\textbf{Monocular depth refinement in MP-SfM~\cite{pataki2025mp}, all test sets.}
All rows run MP-SfM with SuperPoint+LightGlue~\cite{SuperPoint:2018,lindenberger2023lightglue} and MoGe-2~\cite{wang2025moge2} depth, and differ only in
the depth refinement: per-image scale, the dense refinement in MP-SfM, and DeCo (16 basis maps).
We report the AUC of the maximum of rotation and translation error at 1$^\circ$, 5$^\circ$ and 20$^\circ$,
averaged over three runs.
Params/img is the number of depth unknowns per image.
Average reports the unweighted mean across the five ETH3D or four SMERF test-set groups shown. Each dataset is divided into subsets based on the degree of visual overlap.}
\label{tab:sfm-supp}
\small
\setlength{\tabcolsep}{3pt}
\setlength{\arrayrulewidth}{0.8pt}

\begin{tabular}{@{}lr @{\hspace{6pt}} ccc @{\hspace{6pt}} ccc @{\hspace{6pt}} ccc @{\hspace{6pt}} ccc @{\hspace{6pt}} ccc | ccc@{}}
\toprule
& & \multicolumn{18}{c}{\textbf{ETH3D}} \\
\cmidrule(l){3-20}
& & \multicolumn{3}{c}{Minimal}
& \multicolumn{3}{c}{$<$5\%}
& \multicolumn{3}{c}{$<$10\%}
& \multicolumn{3}{c}{$<$30\%}
& \multicolumn{3}{c}{All}
& \multicolumn{3}{|c@{}}{Average} \\
\cmidrule(l{4pt}r{4pt}){3-5}
\cmidrule(l{4pt}r{4pt}){6-8}
\cmidrule(l{4pt}r{4pt}){9-11}
\cmidrule(l{4pt}r{4pt}){12-14}
\cmidrule(l{4pt}r{4pt}){15-17}
\cmidrule(l{4pt}r{4pt}){18-20}
& \smash{\rotatebox[origin=l]{90}{\scriptsize\shortstack[l]{Params/\\img}}}
& 1$^\circ$ & 5$^\circ$ & 20$^\circ$
& 1$^\circ$ & 5$^\circ$ & 20$^\circ$
& 1$^\circ$ & 5$^\circ$ & 20$^\circ$
& 1$^\circ$ & 5$^\circ$ & 20$^\circ$
& 1$^\circ$ & 5$^\circ$ & 20$^\circ$
& 1$^\circ$ & 5$^\circ$ & 20$^\circ$ \\
\midrule
Scale & 1
& \better{27.3} & \best{55.9} & \better{70.7}
& 26.1 & 56.0 & \better{70.0}
& 29.5 & \better{57.9} & \best{70.7}
& 53.2 & 77.4 & 85.2
& 70.6 & 87.2 & \better{91.8}
& 41.3 & 66.9 & \better{77.7} \\
Dense & 1.6M
& \best{27.9} & 55.5 & \best{71.2}
& \best{28.3} & \best{57.4} & \best{71.2}
& \better{30.7} & \best{58.3} & \best{70.7}
& \better{56.9} & \better{79.5} & \best{86.2}
& \better{73.9} & \best{88.3} & \best{92.1}
& \better{43.5} & \best{67.8} & \best{78.3} \\
DeCo & 17
& \best{27.9} & \better{55.7} & 70.2
& \better{27.7} & \better{56.5} & 69.9
& \best{32.7} & \better{57.9} & \better{69.7}
& \best{59.9} & \best{79.9} & \better{86.1}
& \best{74.5} & \better{88.0} & 91.6
& \best{44.5} & \better{67.6} & 77.5 \\
\bottomrule
\end{tabular}

\vspace{6pt}

\begin{tabular}{@{}lr @{\hspace{6pt}} ccc @{\hspace{6pt}} ccc @{\hspace{6pt}} ccc @{\hspace{6pt}} ccc | ccc@{}}
\toprule
& & \multicolumn{15}{c}{\textbf{SMERF}} \\
\cmidrule(l){3-17}
& & \multicolumn{3}{c}{Minimal}
& \multicolumn{3}{c}{Low}
& \multicolumn{3}{c}{Medium}
& \multicolumn{3}{c}{High}
& \multicolumn{3}{|c@{}}{Average} \\
\cmidrule(l{4pt}r{4pt}){3-5}
\cmidrule(l{4pt}r{4pt}){6-8}
\cmidrule(l{4pt}r{4pt}){9-11}
\cmidrule(l{4pt}r{4pt}){12-14}
\cmidrule(l{4pt}r{4pt}){15-17}
& \smash{\rotatebox[origin=l]{90}{\scriptsize\shortstack[l]{Params/\\img}}}
& 1$^\circ$ & 5$^\circ$ & 20$^\circ$
& 1$^\circ$ & 5$^\circ$ & 20$^\circ$
& 1$^\circ$ & 5$^\circ$ & 20$^\circ$
& 1$^\circ$ & 5$^\circ$ & 20$^\circ$
& 1$^\circ$ & 5$^\circ$ & 20$^\circ$ \\
\midrule
Scale & 1
& 8.9 & \best{39.5} & \better{65.2}
& 5.5 & 25.1 & \best{45.2}
& 14.7 & 44.7 & \better{66.2}
& 33.6 & 63.0 & 77.8
& 15.7 & 43.1 & \better{63.6} \\
Dense & 1.6M
& \better{9.1} & \better{38.7} & \best{65.7}
& \better{5.6} & \better{25.2} & 43.3
& \better{18.0} & \better{47.6} & \best{68.6}
& \better{43.2} & \better{68.1} & \better{80.5}
& \better{19.0} & \better{44.9} & \best{64.5} \\
DeCo & 17
& \best{9.6} & 35.4 & 60.0
& \best{6.8} & \best{26.4} & \better{44.4}
& \best{21.9} & \best{48.8} & 65.2
& \best{53.5} & \best{74.8} & \best{82.4}
& \best{23.0} & \best{46.4} & 63.0 \\
\bottomrule
\end{tabular}
\end{table*}

\section{Basis Maps}\label{suppl:vis}
\begin{figure*}[t]
    \centering
    \includegraphics[width=0.99\textwidth]{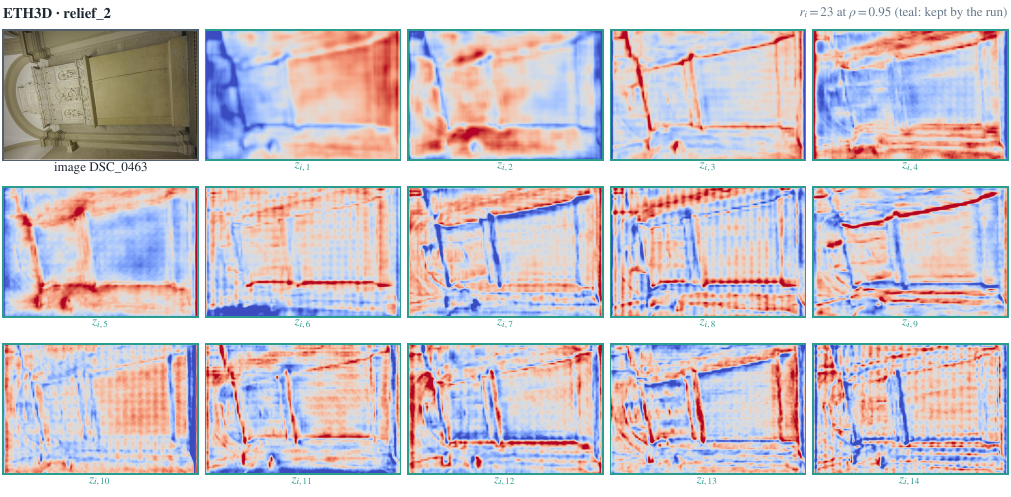}
    \par\smallskip
    \includegraphics[width=0.99\textwidth]{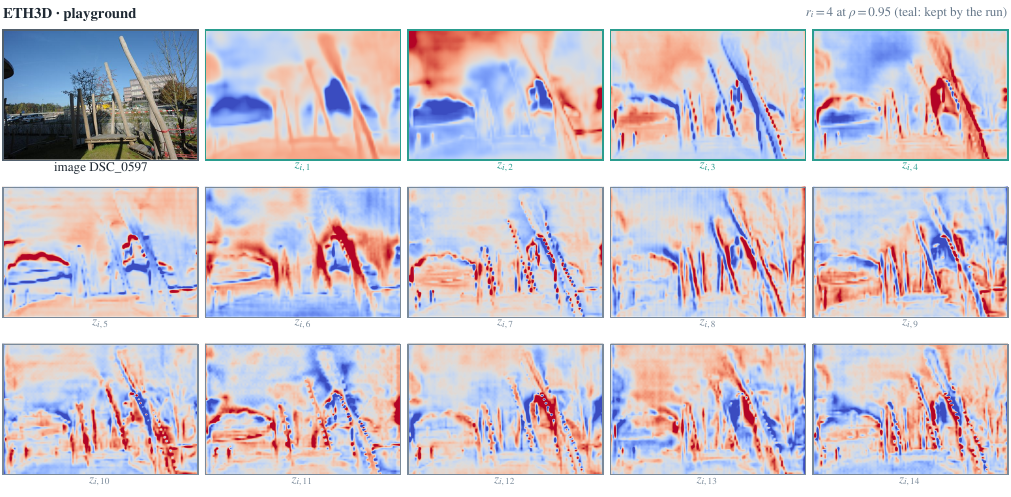}
    \par\smallskip

    \caption{\textbf{Basis maps for ETH3D.} Randomly sampled basis maps from ETH3D~\cite{eth3d:2017}}
    \label{fig:basis-maps-eth3d}
\end{figure*}

\begin{figure*}[t]
    \centering
    \includegraphics[width=0.99\textwidth]{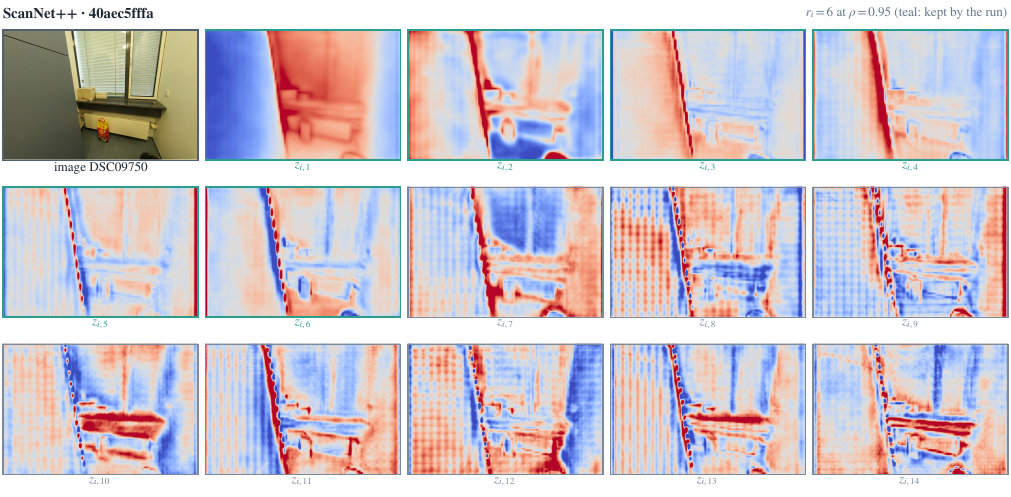}
    \par\smallskip
    \includegraphics[width=0.99\textwidth]{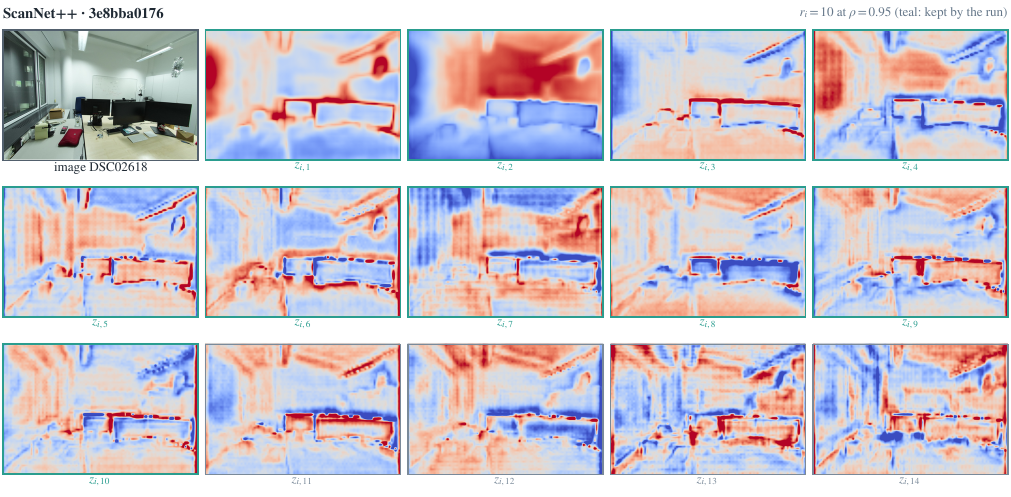}
    \par\smallskip

    \caption{\textbf{Basis maps for ScanNet++.} Randomly sampled basis maps from ScanNet++~\cite{yeshwanth2023scannet++}}
    \label{fig:basis-maps-scannetpp}
\end{figure*}

\begin{figure*}[t]
    \centering
    \includegraphics[width=0.99\textwidth]{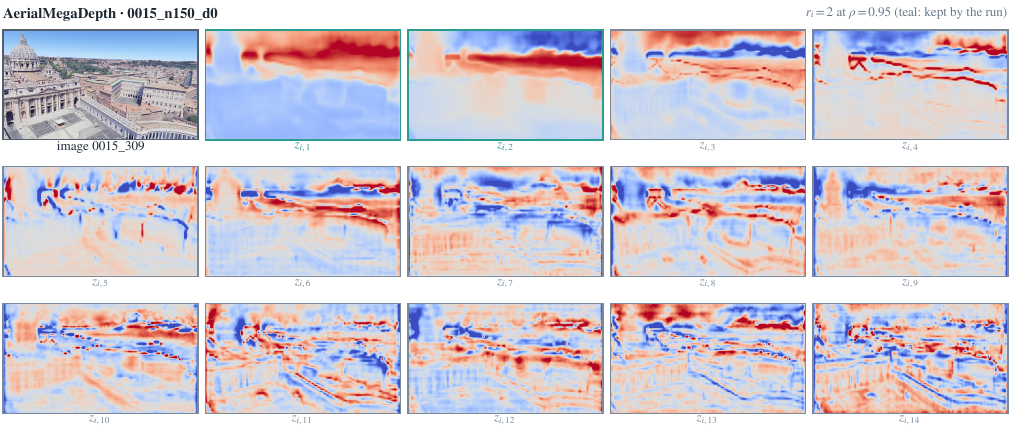}
    \par\smallskip
    \includegraphics[width=0.99\textwidth]{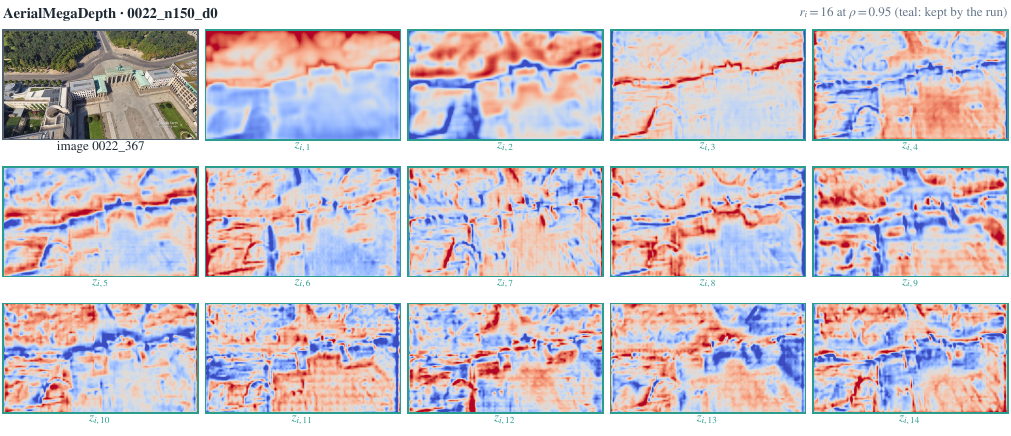}
    \par\smallskip

    \caption{\textbf{Basis maps for AerialMegaDepth.} Randomly sampled basis maps from AerialMegaDepth~\cite{vuong2025aerialmegadepth}}
    \label{fig:basis-maps-amd}
\end{figure*}

In this section, we visualize our basis maps for two images from each of the datasets: ETH3D~\cite{eth3d:2017}, ScanNet++~\cite{yeshwanth2023scannet++}, and AerialMegaDepth~\cite{vuong2025aerialmegadepth} (see \cref{fig:basis-maps-eth3d,fig:basis-maps-scannetpp,fig:basis-maps-amd}). The first component typically segments the image into a few large regions. The remaining components are more localized, with a strong emphasis on edges. There also exist some grid-like artifacts. Why these artifacts appear could serve as a starting point for improving the basis representation in future work.

\section{Additional Visualizations}
\label{sec:additional-visualizations}

\subsection{Multi-view Depth Error Maps}\label{suppl:vis-depth-error-map-multi}
\begin{figure*}[t]
    \centering
    \includegraphics[width=0.99\textwidth]{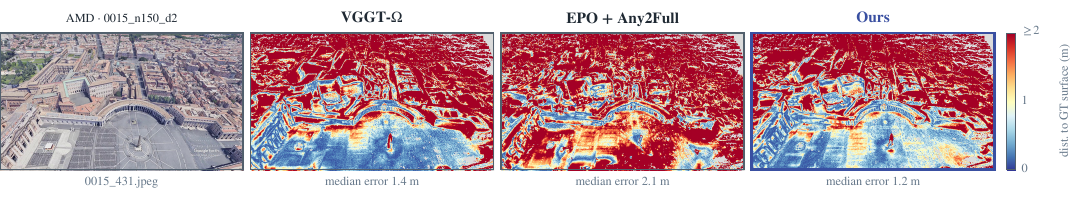}
    \par\smallskip
    \includegraphics[width=0.99\textwidth]{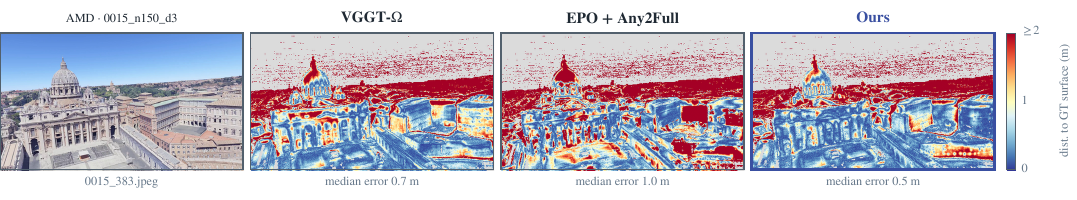}
    \par\smallskip
    \includegraphics[width=0.99\textwidth]{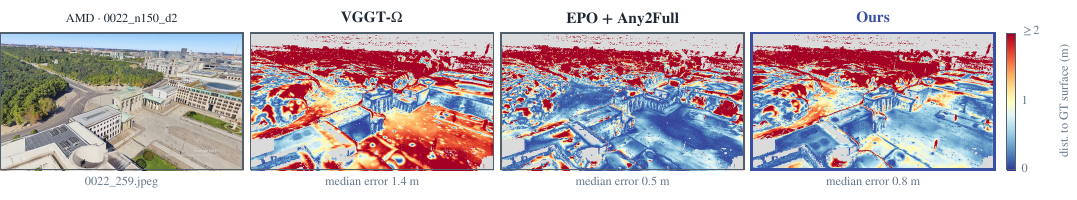}
    \par\smallskip
    \includegraphics[width=0.99\textwidth]{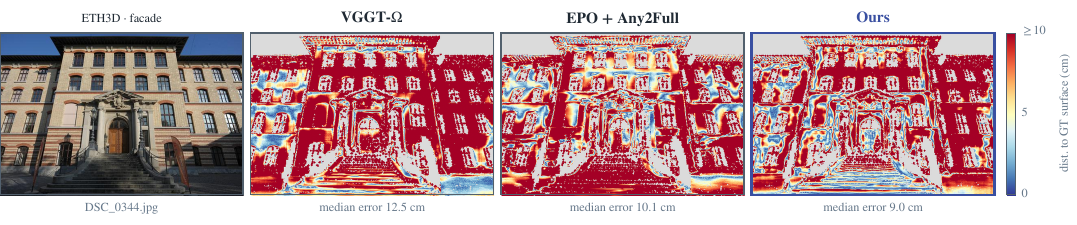}
    \par\smallskip
    \includegraphics[width=0.99\textwidth]{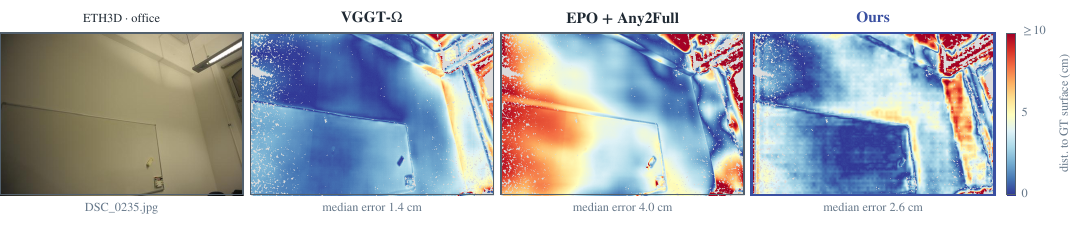}
    \par\smallskip
    \includegraphics[width=0.99\textwidth]{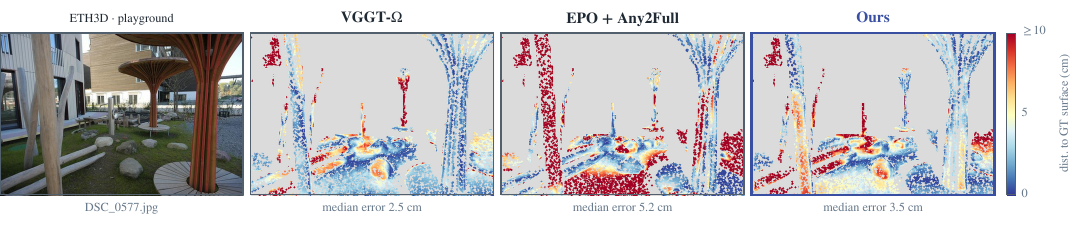}

    \caption{\textbf{Depth error maps from multi-view.} Non-cherry-picked depth error maps of our multi-view method from AerialMegaDepth~\cite{vuong2025aerialmegadepth} (top 3 rows) and ETH3D~\cite{eth3d:2017} (bottom 3).}
    \label{fig:corr-depth-map-supp1}
\end{figure*}

\begin{figure*}[t]
    \centering
    \par\smallskip
    \includegraphics[width=0.99\textwidth]{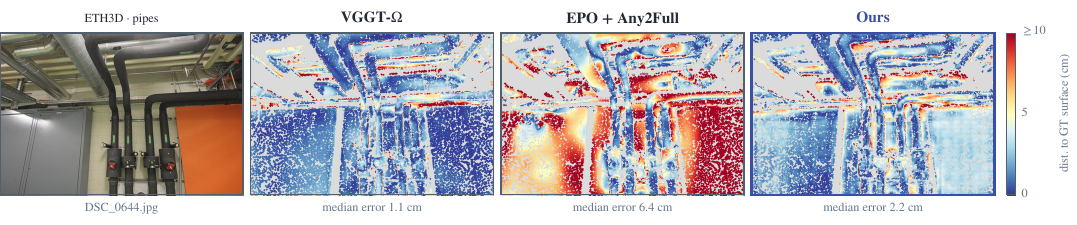}
    \includegraphics[width=0.99\textwidth]{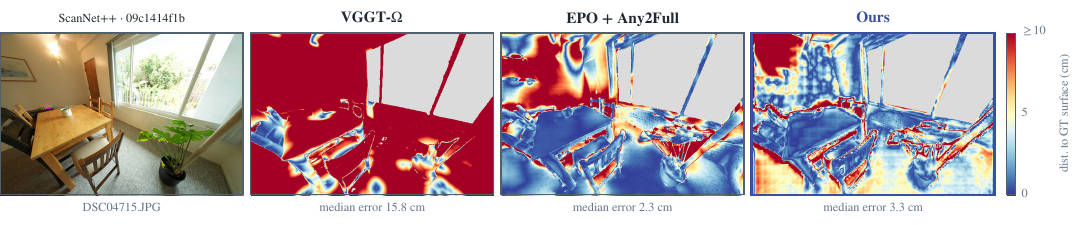}
    \par\smallskip
    \includegraphics[width=0.99\textwidth]{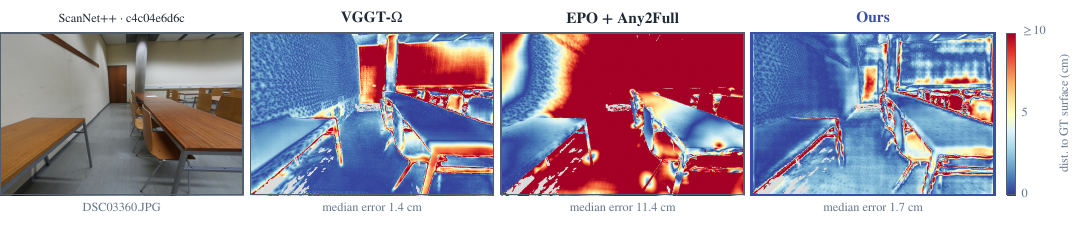}
    \par\smallskip
    \includegraphics[width=0.99\textwidth]{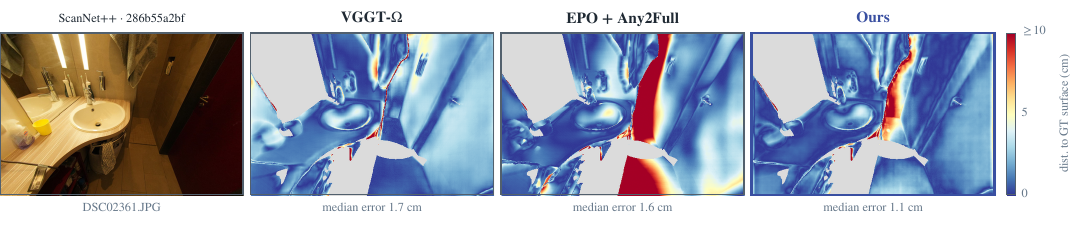}
    \includegraphics[width=0.99\textwidth]{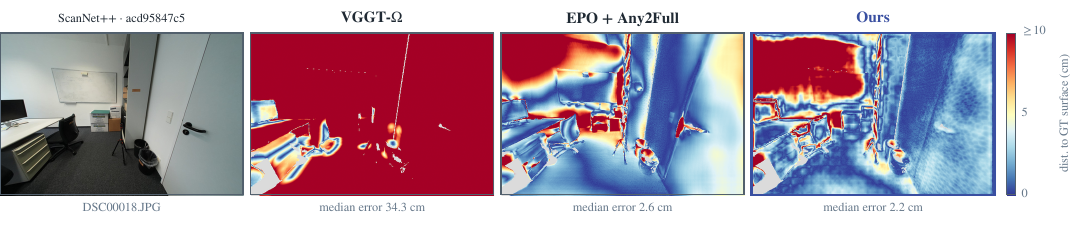}
    \caption{\textbf{Depth error maps from multi-view.} Non-cherry-picked depth error maps of our multi-view method from ETH3D~\cite{eth3d:2017} (top row) and ScanNet++~\cite{yeshwanth2023scannet++} (bottom 4 rows).}
    \label{fig:corr-depth-map-supp2}
\end{figure*}

Here, we visualize additional depth error maps in the multi-view experiment in \cref{sec:results:depth}. The method that gives the best depth map varies across samples. These 12 samples (including \cref{fig:corr-depth-map-single}) are randomly sampled from the three test datasets~\cite{eth3d:2017,yeshwanth2023scannet++,vuong2025aerialmegadepth}. The large benefit of \ours~is that it is never the worst of the variants, and is best in 6 of 12 cases (ranking methods by median depth error). The visualizations are shown in \cref{fig:corr-depth-map-supp1,fig:corr-depth-map-supp2}.

\subsection{Single-view Depth Error Maps}\label{suppl:vis-depth-error-map-mono}
\begin{figure*}[t]
    \centering
    \includegraphics[width=0.99\textwidth]{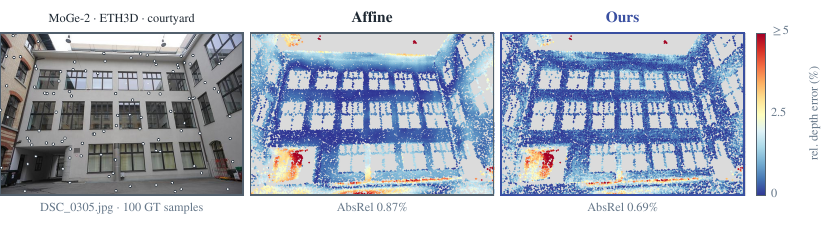}
    \par\smallskip
    \includegraphics[width=0.99\textwidth]{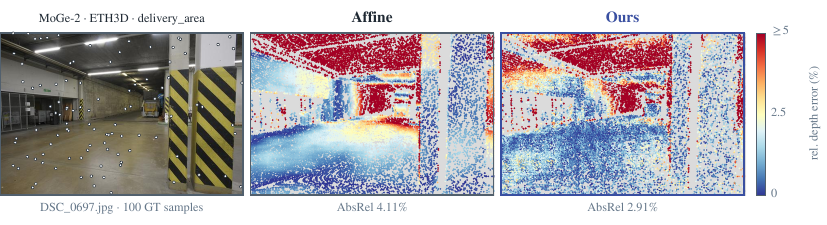}
    \par\smallskip
    \includegraphics[width=0.99\textwidth]{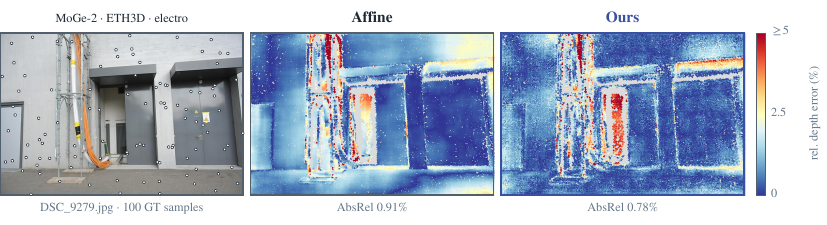}
    \par\smallskip
    \includegraphics[width=0.99\textwidth]{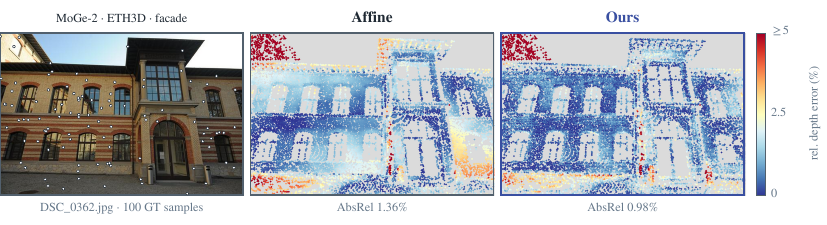}

    \caption{\textbf{Depth completion error map.} Non-cherry-picked depth error maps after depth completion from $100$ samples using affine correction and \ours~on ETH3D~\cite{eth3d:2017} for the monocular depth estimator MoGe-2~\cite{wang2025moge2}.}
    \label{fig:corr-depth-map1}
\end{figure*}

\begin{figure*}[t]
    \centering
    \par\smallskip
    \includegraphics[width=0.99\textwidth]{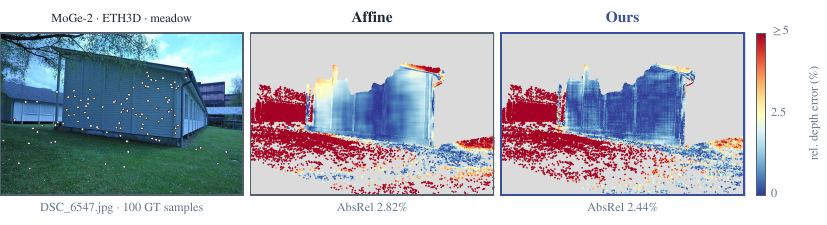}
    \par\smallskip
    \includegraphics[width=0.99\textwidth]{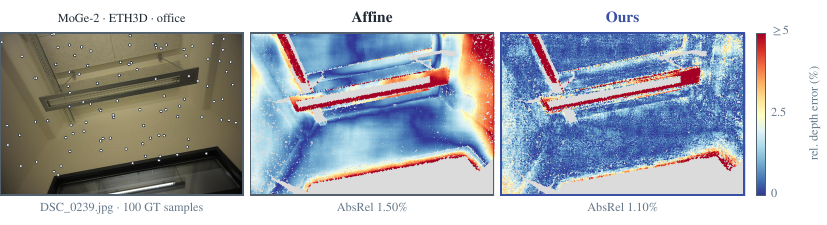}
    \par\smallskip
    \includegraphics[width=0.99\textwidth]{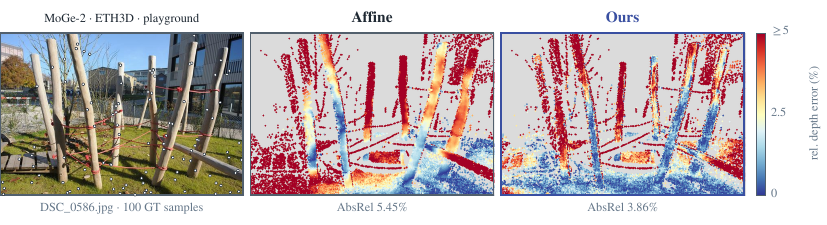}
    \par\smallskip
    \includegraphics[width=0.99\textwidth]{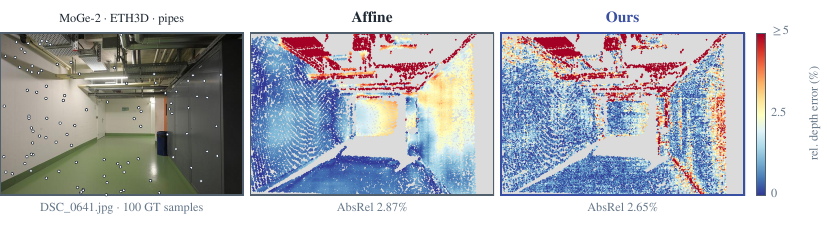}

    \caption{\textbf{Depth completion error map.} Non-cherry-picked depth error maps after depth completion from $100$ samples using affine correction and \ours~on ETH3D~\cite{eth3d:2017} for the monocular depth estimator MoGe-2~\cite{wang2025moge2}.}
    \label{fig:corr-depth-map2}
\end{figure*}

\begin{figure*}[t]
    \centering
    \includegraphics[width=0.99\textwidth]{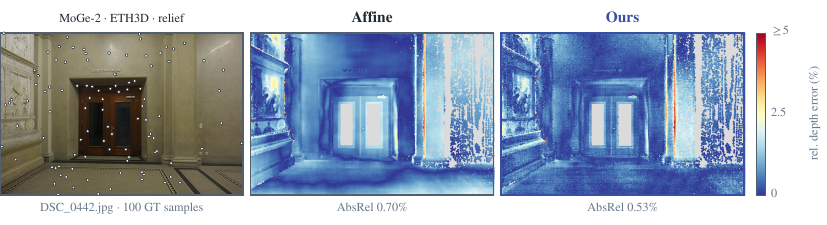}
    \par\smallskip
    \includegraphics[width=0.99\textwidth]{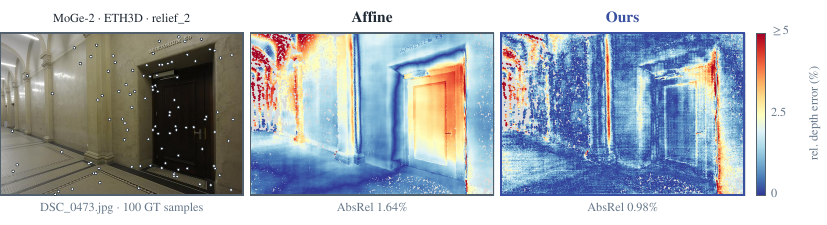}
    \par\smallskip
    \includegraphics[width=0.99\textwidth]{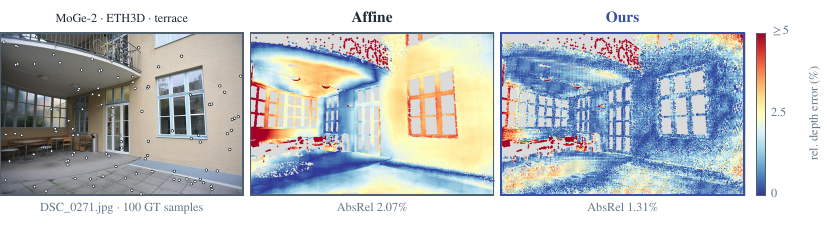}
    \par\smallskip
    \includegraphics[width=0.99\textwidth]{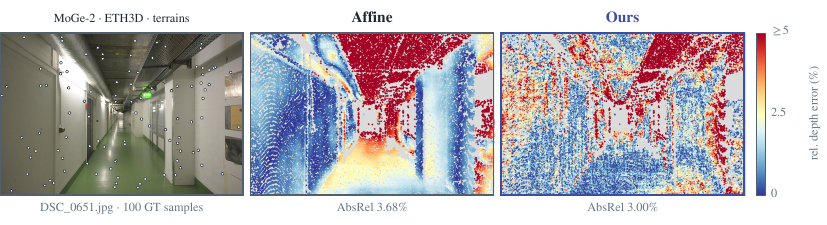}
    \caption{\textbf{Depth completion error map.} Non-cherry-picked depth error maps after depth completion from $100$ samples using affine correction and \ours~on ETH3D~\cite{eth3d:2017} for the monocular depth estimator MoGe-2~\cite{wang2025moge2}.}
    \label{fig:corr-depth-map3}
\end{figure*}

We visualize the depth error maps from depth completion for each of the remaining scenes of ETH3D, besides the one presented in \cref{fig:depth-completion-main}, in \cref{fig:corr-depth-map1,fig:corr-depth-map2,fig:corr-depth-map3}. \ours~is better than the affine alignment method for all cases when ranking by the AbsRel metric, showing the effectiveness of our parametrization. 

\subsection{Segmentation Scale Factors}\label{sec:more_segment_error_examples}
In this section, we present four additional examples of scale misalignment across segments, each from a different scene in the ETH3D dataset~\cite{eth3d:2017} (see \cref{fig:segment-suppl}).  In each example, panel (f) shows that the optimal scale varies between segments, even among segments at the same depth.
As a consequence, affine alignment is not enough to correct the depth estimates. To accommodate large segments, we fit a constant scale by least squares within each segment and depth bin.

\begin{figure*}[p]
    \centering

    \begin{subfigure}{0.99\textwidth}
        \centering
        \includegraphics[width=\linewidth]{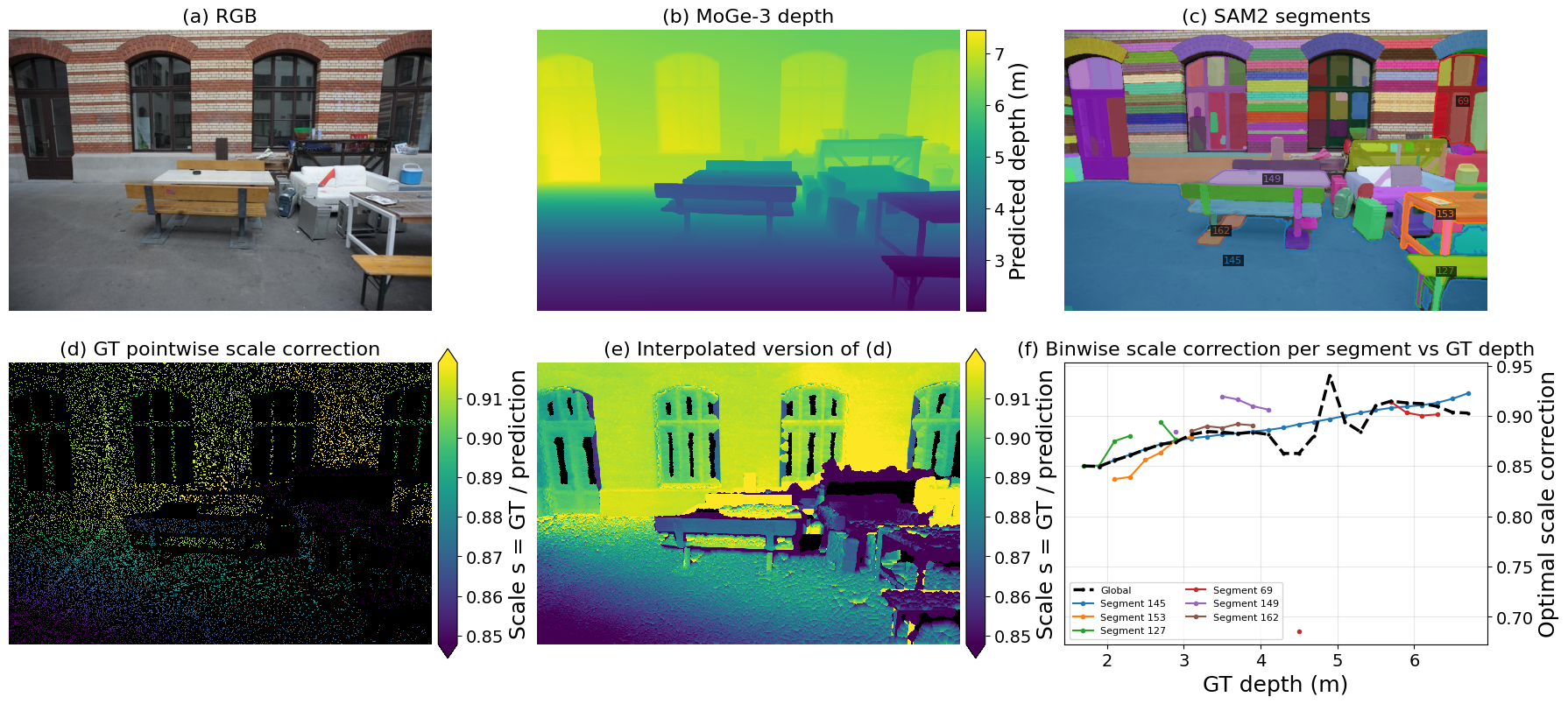}
        \caption{Courtyard}
        \label{fig:eth3d_courtyard}
    \end{subfigure}

    \vspace{2.5em}

    \begin{subfigure}{0.99\textwidth}
        \centering
        \includegraphics[width=\linewidth]{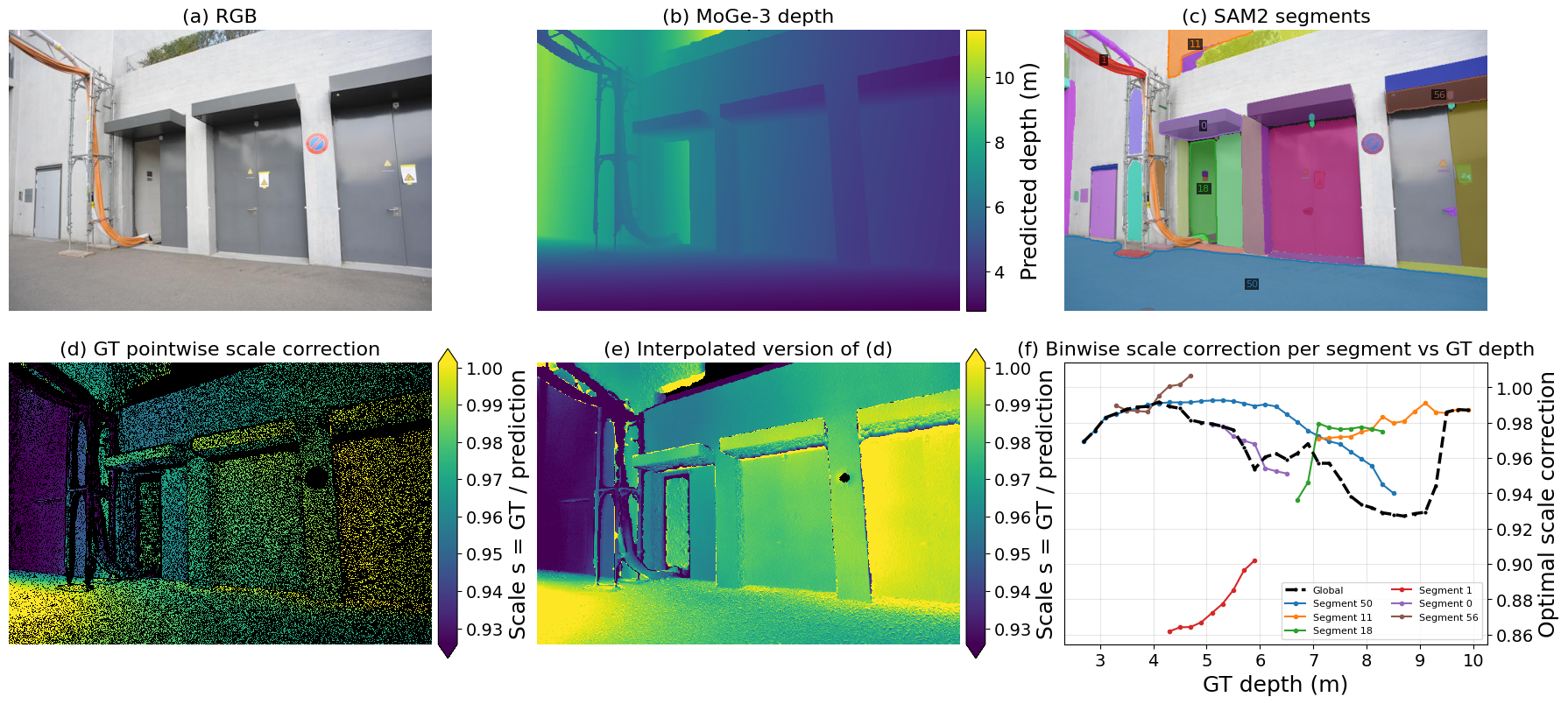}
        \caption{Electro}
        \label{fig:eth3d_electro}
    \end{subfigure}

 \label{fig:moge_scale_vs_distance_and_segments_more_examples}
\end{figure*}

\begin{figure*}[p]
    \ContinuedFloat
    \centering

    \begin{subfigure}{0.99\textwidth}
        \centering
        \includegraphics[width=\linewidth]{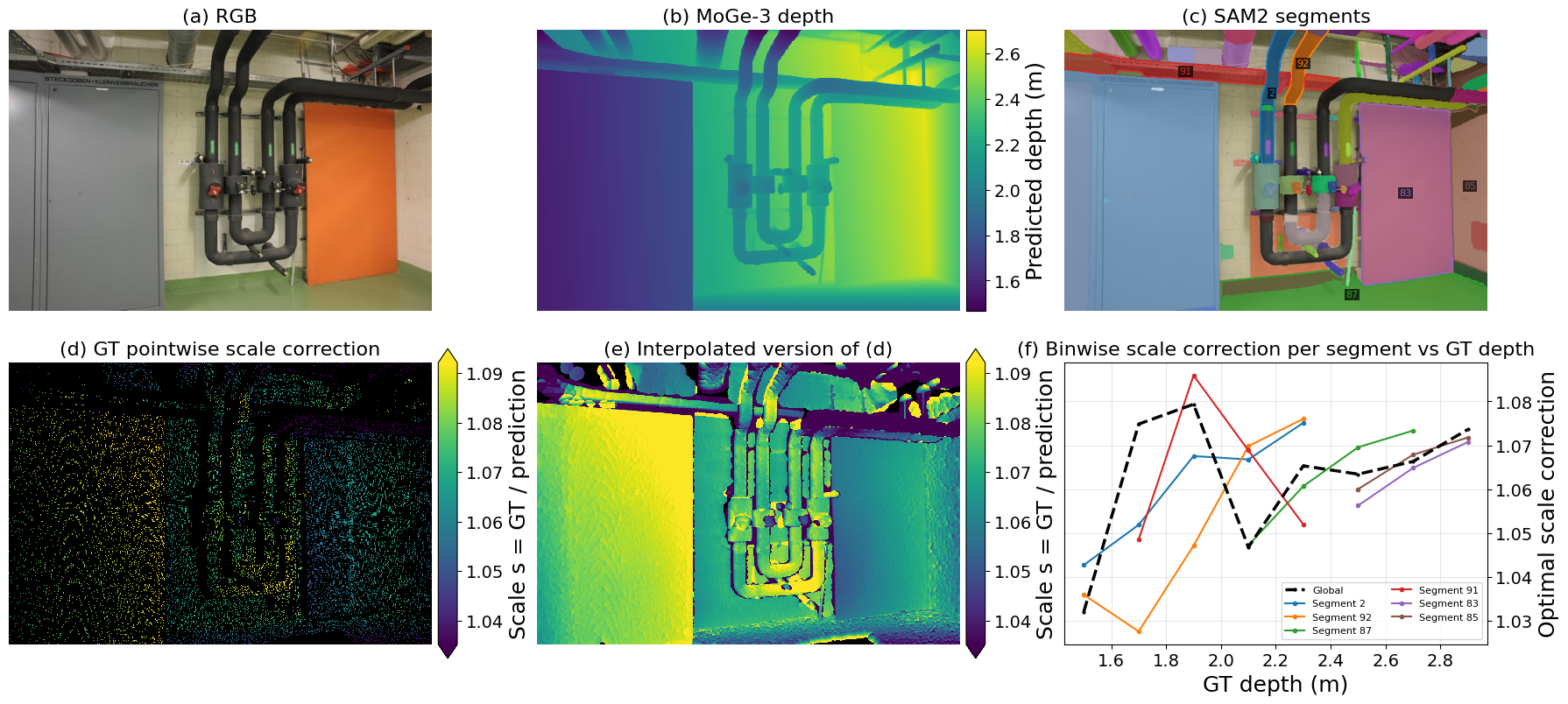}
        \caption{Pipes}
        \label{fig:eth3d_pipes}
    \end{subfigure}

    \vspace{2.5em}

    \begin{subfigure}{0.99\textwidth}
        \centering
        \includegraphics[width=\linewidth]{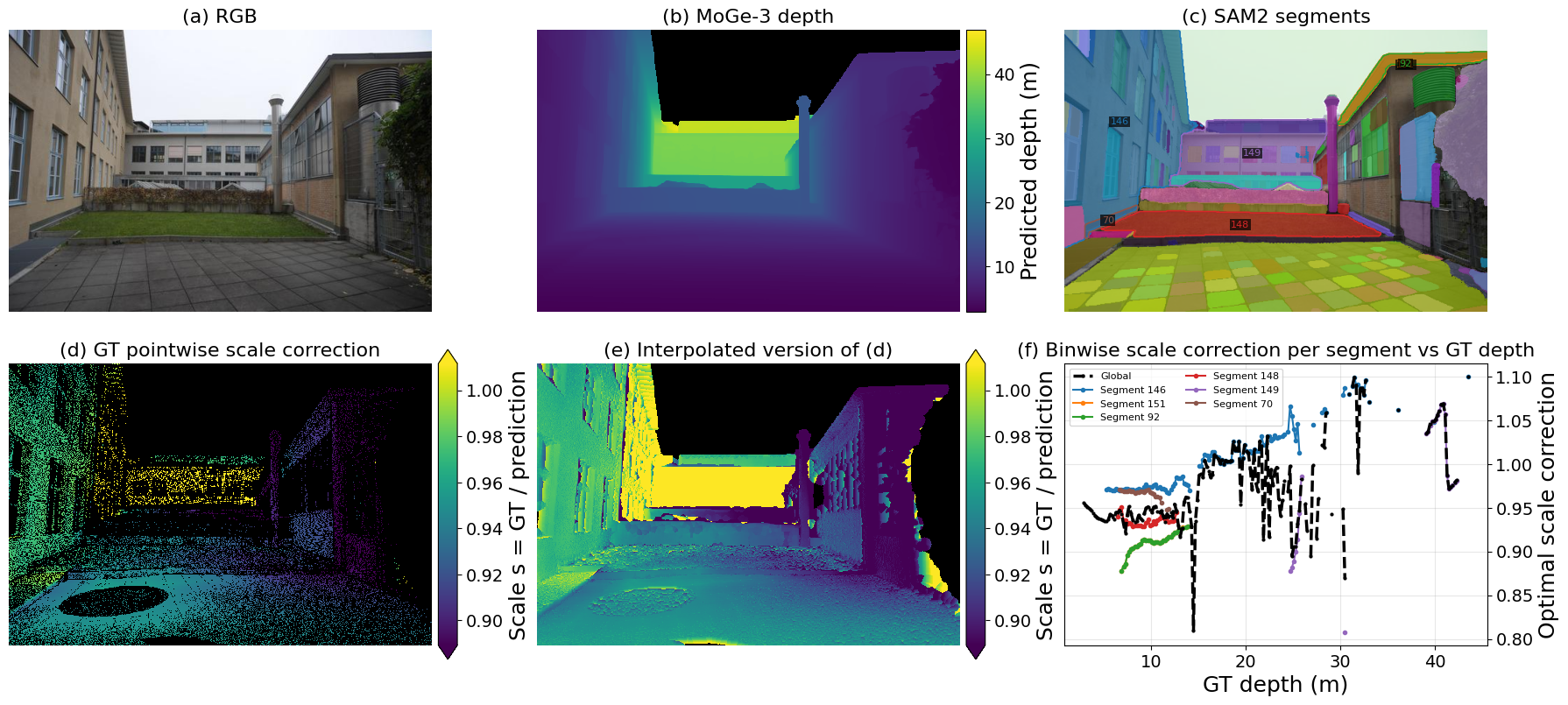}
        \caption{Terrace}
        \label{fig:eth3d_terrace}
    \end{subfigure}

    \caption{
        \textbf{Scale corrections between MoGe-3 predictions and laser-scan depth within SAM2 segments and GT-depth bins.}
        Each subfigure shows a different ETH3D scene.
        The six panels in each scene show:
        (a) RGB image;
        (b) predicted depth;
        (c) SAM2~\cite{ravi2025sam} segmentation;
        (d) pointwise scale $s=d_{\mathrm{GT}}/d_{\mathrm{MoGe}}$;
        (e) scale correction after nearest-neighbor GT filling;
        (f) least-squares scale corrections per SAM segment and GT-depth bin.
    }
    \label{fig:segment-suppl}
\end{figure*}

\end{document}